\documentclass{article}

\usepackage{microtype}
\usepackage{graphicx}
\usepackage{subcaption}
\usepackage{booktabs}

\usepackage{hyperref}

\usepackage[preprint]{icml2027}

\usepackage{amsmath}
\usepackage{amssymb}
\usepackage{mathtools}
\usepackage{amsthm}

\usepackage[capitalize,noabbrev]{cleveref}

\theoremstyle{plain}

\theoremstyle{definition}

\theoremstyle{remark}

\usepackage[textsize=tiny]{todonotes}

\usepackage{dsfont}
\usepackage{placeins}
\usepackage{float}
\usepackage{xcolor}
\usepackage{bookmark}

\newcommand{\fsname}{FieldSense-v0.5}
\newcommand{\corpus}{\textsc{MP20-Instructions}}
\newcommand{\ff}{\mbox{FieldForge-2}}
\newcommand{\yes}{\scalebox{0.8}{$\bigcirc$}}
\newcommand{\no}{$\times$}
\newcommand{\yessep}{\yes\rlap{$^{\ast}$}}
\newcommand{\yescoarse}{\yes\rlap{$^{\mathrm{c}}$}}

\AtBeginDocument{\renewcommand{\today}{December 25, 2026}}

\icmltitlerunning{Conditional Crystal Flows Are Multi-Task Materials Designers}

\begin{document}
\twocolumn[
  \icmltitle{FieldForge-2: Conditional Crystal Flows Are Multi-Task Materials Designers}
  \icmlsetsymbol{equal}{*}
  \icmlsetsymbol{corr}{\textdagger}
  \begin{icmlauthorlist}
    \icmlauthor{Canhui Li}{equal,pku,fq}
    \icmlauthor{Caiyuan Ye}{equal,fq,iop,ucas}
    \icmlauthor{Hanyu Gao}{fq,ucas,ia}
    \icmlauthor{Ziyan Chen}{fq,iop,ucas}
    \icmlauthor{Quansheng Wu}{iop,ucas}
    \icmlauthor{Liwei Wang}{pku,cmlr,corr}
    \icmlauthor{Chenlin Chai}{fq,corr}
  \end{icmlauthorlist}
  \icmlaffiliation{pku}{State Key Laboratory of General Artificial Intelligence, School of Intelligence Science and Technology, Peking University, Beijing, China}
  \icmlaffiliation{fq}{FieldQuantum Research Institute \& FieldQuantum Frontier Research Institute, Beijing, China}
  \icmlaffiliation{iop}{Beijing National Laboratory for Condensed Matter Physics and Institute of Physics, Chinese Academy of Sciences, Beijing, China}
  \icmlaffiliation{ucas}{University of Chinese Academy of Sciences, Beijing, China}
  \icmlaffiliation{ia}{Institute of Automation, Chinese Academy of Sciences, Beijing, China}
  \icmlaffiliation{cmlr}{Center for Machine Learning Research, Peking University, Beijing, China}
  \icmlcorrespondingauthor{\mbox{Liwei Wang}}{\mbox{wanglw@pku.edu.cn}}
  \icmlcorrespondingauthor{\mbox{Chenlin Chai}}{\mbox{chaichenlin@fieldquanta.com}}
  \icmlkeywords{crystal generation, conditional generation, inverse design}
  \vskip 0.3in
]
\printAffiliationsAndNotice{\icmlEqualContribution, \textsuperscript{\textdagger}Corresponding authors.\ }

\begin{abstract}
Deep generative models show growing promise in inorganic crystal design, yet remain divided into separate specialists for isolated tasks.
We present \ff{}, a conditional rectified-flow generator that consolidates multi-property inverse design, crystal structure prediction (CSP), and de novo generation (DNG) in one shared model via two lightweight conditioning modules.
Pairing single-stage hybrid pretraining on a large-scale language--crystal corpus with joint post-training, \ff{} boosts discovery yield across conditional and unconditional regimes.
We also establish a standardised unified benchmark across public crystal datasets to measure conditional generation quality.
Under this protocol, a single \ff{} model matches or outperforms state-of-the-art (SOTA) task-specific baselines across diverse conditional generation tasks, while achieving competitive performance on DNG and CSP benchmarks.
Combined with a natural-language interface, our flow-based crystal generator highlights its potential as a
core component of general-purpose systems for complex crystal inverse design.
\end{abstract}

\section{Introduction}

Inverse design aims to identify functional inorganic crystals directly from target properties \citep{zunger2018inverse,butler2018machine}, forming a discovery loop across generation, screening, synthesis, and characterisation. Because the combined compositional and structural space is astronomically large \citep{davies2016computational}, exhaustive first-principles screening \citep{jain2013mp} and trial-and-error experiments remain intractable. While machine-learning interatomic potentials (MLIPs) \citep{chen2022m3gnet,batatia2022mace,deng2023chgnet}, autonomous synthesis \citep{szymanski2023alab}, and automated diffraction characterisation \citep{gao2026xdecomposer} have accelerated downstream stages, candidate generation remains a primary bottleneck. Diffusion and flow-matching models \citep{xie2022cdvae,jiao2023diffcsp,miller2024flowmm,fieldforgeprior} have therefore emerged to propose physically plausible crystals before costly density functional theory (DFT) verification and synthesis.

Crystal generation is relatively mature for two constrained tasks, namely unconditional de novo generation (DNG) \citep{zeni2025mattergen,betala2026lemat} and fixed-composition crystal structure prediction (CSP) evaluated by match rate \citep{jiao2023diffcsp,martirossyan2025glitter}. Real-world inverse design, however, rarely reduces to unguided sampling or fixed stoichiometry, instead imposing coupled discrete and continuous targets. For instance, discovering a wide-bandgap cubic spinel oxide for a solar-blind deep-UV photodetector \citep{tsai2018zngao} simultaneously constrains composition, symmetry, and electronic properties.

\begin{figure*}[!t]
\centering
\includegraphics[width=\textwidth]{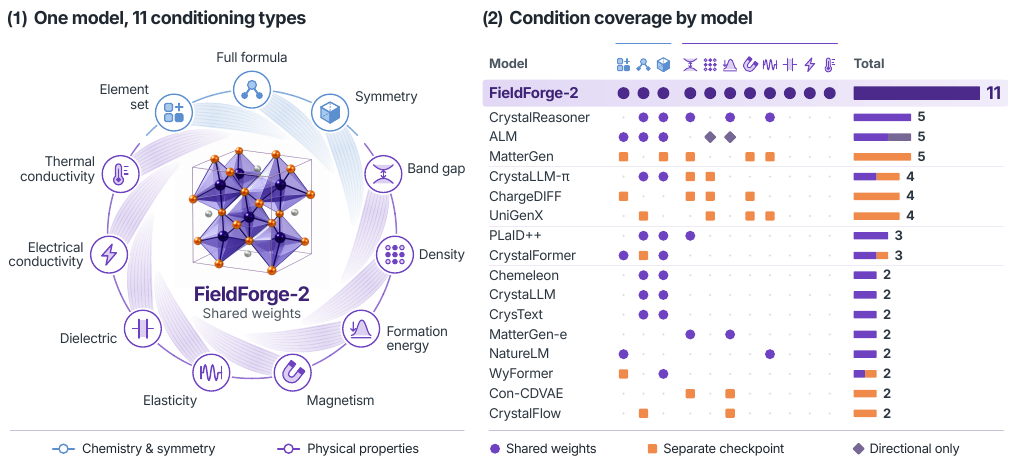}
\caption{\textbf{Conditioning capabilities of released crystal generators.} \textbf{(1)} Eleven chemical, symmetry, and physical-property conditioning types supported by \ff{} with shared weights. \textbf{(2)} Condition coverage across 16 prior released models, distinguishing shared-weight support (purple circles), separate task-specific checkpoints (orange squares), and directional-only editing (grey diamonds). Full breakdown in Appendix~\ref{app:cap-comp}.}
\label{fig:capability}
\end{figure*}

Extending generative models to multi-property inverse design exposes three fundamental limitations. As summarised in Figure~\ref{fig:capability}, existing conditional generators target isolated properties or narrow subsets \citep{zeni2025mattergen,park2026chargediff}, relying on separate task-specific checkpoints rather than unified compositional control. Furthermore, standard pretraining fits empirical distributions rather than physical criteria, while existing post-training mainly targets unconditional stability and diversity \citep{park2025chemeleon2}, fixed-composition CSP \citep{hoellmer2026omatgirl}, or selected property objectives \citep{chen2025matinvent,wu2026crystalreasoner,xu2026plaid}. Jointly improving adherence to many continuous property targets and unconditional discovery within one flow model remains underexplored. Finally, conditional generation lacks a large-scale, physically verifiable dataset and unified evaluation standard, as prior works use incompatible evaluators \citep{okuda2026mattergene} or qualitative directional edits \citep{edamadaka2026alm}.

\begin{figure*}[!t]
\centering
\includegraphics[width=\textwidth]{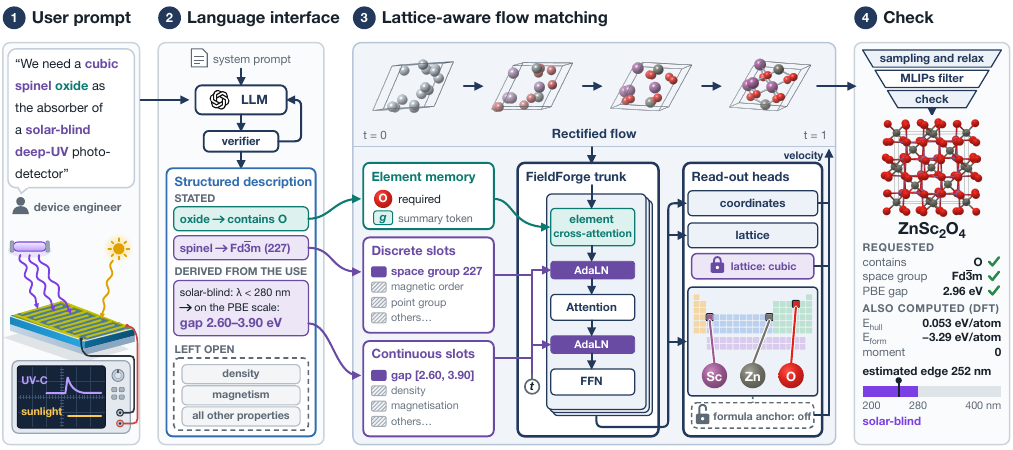}
\caption{\textbf{Overview of the \ff{} workflow for crystal inverse design.}
\textbf{(1)} A natural-language prompt specifies the target material
requirements.
\textbf{(2)} A frozen external LLM with a verifier parses the input into structured elemental constraints and physical property targets while leaving unmentioned attributes masked.
\textbf{(3)} Typed slots and element memory condition the trainable rectified-flow trunk via AdaLN and cross-attention to jointly generate atomic species, coordinates, and lattices.
\textbf{(4)} Sampled crystals are relaxed, filtered for stability, and verified
against the requested properties.
}
\label{fig:overview}
\end{figure*}

To address these limitations, we introduce \ff{}, a conditional crystal flow unifying multi-property inverse design, CSP, and DNG within one model (Figure~\ref{fig:overview}). As the generative entry point of the discovery loop, \ff{} pairs a pluggable large language model (LLM) interface with a FieldForge flow backbone \citep{fieldforgeprior} augmented by two lightweight conditioning modules for continuous physicochemical properties and for discrete symmetry and elemental constraints. Generated crystals are then relaxed with MLIPs and verified by DFT to prioritise viable candidates for synthesis and diffraction characterisation. On MP-20 \citep{xie2022cdvae}, we construct \corpus{} and train \ff{} via single-stage hybrid pretraining followed by online joint post-training with verifiable physical feedback, elevating both conditional adherence and unconditional discovery yield within shared weights. Under a unified MP-20 evaluation protocol, \ff{} matches or surpasses open-source specialists across conditional tasks, CSP, and DNG. Our main contributions are summarised as follows:

$\bullet$~\textbf{Unified multi-task crystal generation.}
We introduce \ff{}, a flow-based crystal generator that unifies multi-property conditional generation, crystal structure prediction, and de novo generation within a single model.

$\bullet$~\textbf{Multi-conditional, diversity-preserving training procedure.}
We design a two-stage training pipeline combining hybrid multi-task pretraining with stable, collapse-resistant joint post-training driven by verifiable physical feedback.

$\bullet$~\textbf{Standardised benchmark for conditional crystal generation.}
We establish a unified evaluation benchmark for conditional crystal generation to assess crystal inverse-design models on downstream tasks.

$\bullet$~\textbf{State-of-the-art performance across downstream tasks.}
Evaluated under our benchmarks, \ff{} matches or surpasses domain-specific state-of-the-art specialist models across various downstream tasks.

\section{Related Work}
\label{sec:related}

\textbf{Periodic crystal generative models.}
Generating inorganic crystals requires jointly modelling discrete atomic species, fractional coordinates, and periodic lattice geometry. Early models pioneered atomic diffusion \citep{xie2022cdvae}, while DiffCSP \citep{jiao2023diffcsp} and MatterGen \citep{zeni2025mattergen} introduced joint lattice and coordinate denoising for complete unit cells. Flow-based frameworks further generalise transport on periodic manifolds via Riemannian and conditional flows, Bayesian flows, and stochastic interpolants \citep{miller2024flowmm,luo2025crystalflow,wu2025crysbfn,hoellmer2025omatg}. Recent Transformer backbones unify molecules and crystals in a shared latent space \citep{joshi2025adit}, encode periodic geometry in lightweight parameterisations \citep{crystalite2026}, transfer representations from interatomic potentials \citep{zhang2026crystalrepa}, and consolidate CSP and DNG within shared weights \citep{seong2026mcflow}. Despite strong performance on CSP and DNG benchmarks \citep{betala2026lemat}, these models remain confined to unconditional sampling or fixed-composition prediction. Built on a periodic Transformer rectified flow \citep{fieldforgeprior}, \ff{} extends a unified backbone to multi-property inverse design alongside CSP and DNG.

\textbf{Conditional inverse design.}
Guiding crystal generation toward target properties follows two paradigms. Physical conditioning injects targets via conditional latent priors \citep{ye2024concdvae,luo2024condcdvae}, task-specific diffusion adapters \citep{zeni2025mattergen}, or joint generation with electronic descriptors such as charge densities and Bader charges \citep{park2026chargediff,okuda2026mattergene}. Although effective for isolated properties or predefined descriptors, these methods rely on rigid interfaces requiring dedicated adapters or retraining for new targets and multi-constraint combinations. Language-guided methods instead enable open-ended constraint composition by aligning text embeddings with crystal diffusion \citep{park2025chemeleon,edamadaka2026alm} or emitting explicit symmetry-and-coordination reasoning traces \citep{wu2026crystalreasoner}. However, compressing heterogeneous numerical, symmetry, and chemical condition clauses into a single text embedding degrades quantitative precision (Figure~\ref{fig:capability}; Appendix~\ref{app:cap-comp}). Departing from both paradigms, \ff{} pairs an interchangeable LLM front-end with type-matched continuous AdaLN slots and per-site signed element memory, leaving the flow trunk unchanged.

\textbf{Post-training for crystal generation.}
Diffusion and flow-matching pretraining fits empirical distributions without optimising stability, novelty, or constraint satisfaction. Post-training addresses this gap via trajectory-level reinforcement learning \citep{black2024ddpo}. For deterministic flow matching, Flow-GRPO \citep{liu2025flowgrpo} introduces stochastic group-relative policy optimisation, while DiffusionNFT \citep{zheng2026diffusionnft} applies online negative-aware fine-tuning to forward flow objectives. In crystal generation, existing post-training targets unconditional stability \citep{park2025chemeleon2,cao2026crystalformerrl} or fixed-composition CSP \citep{hoellmer2026omatgirl}; yet aggressive online optimisation readily induces elemental, compositional, and structural mode collapse \citep{zugner2026mattergen2}, inflating hit rates via repeated formulas and trivial substitutions at the expense of genuine discovery diversity. \ff{} applies collapse-resistant online joint DiffusionNFT post-training across conditional and unconditional requests, simultaneously improving multi-property adherence and diverse de novo discovery yield without mode collapse.

\section{Problem Formulation}

\subsection{Crystal Generation}

 We represent an $N$-atom periodic crystal in fractional coordinates \citep{jiao2023diffcsp} as
\begin{equation}
x = (A, F, L) \in \mathcal{A}^N \times [0, 1)^{N \times 3} \times \mathbb{R}^{3 \times 3},
\end{equation}
where $A$, $F$, and $L$ ($\det L \neq 0$) denote atomic species, fractional coordinates on $\mathbb{T}^3$, and the unit-cell lattice. Given a design request $r$, we learn a conditional generative model $p_\theta(x \mid r)$ to sample periodic crystals satisfying $r$.

\textbf{Discrete constraints and continuous guidance.} We decompose each
request $r$ into discrete constraints $\mathcal{C}_{\mathrm{disc}}(r)$ and continuous property targets $\mathcal{C}_{\mathrm{cont}}(r)$, defining the feasible set
\begin{equation}
\mathcal{S}(r) = \left\{\, x \;\middle|\;
\begin{aligned}
  &c(x) = 1, &&\forall c \in \mathcal{C}_{\mathrm{disc}}(r),\\
  &y_k(x) \in I_k, &&\forall (k, I_k) \in \mathcal{C}_{\mathrm{cont}}(r)
\end{aligned}
\,\right\}.
\end{equation}
\emph{Discrete constraints} $c \in \mathcal{C}_{\mathrm{disc}}(r)$ are binary predicates over chemical identity, multiplicity, and symmetry, covering required elements, excluded elements, reduced formulas, and crystallographic symmetries. \emph{Continuous property guidance}
$(k, I_k) \in \mathcal{C}_{\mathrm{cont}}(r)$ restricts cell-level properties $y_k(x) \in \mathbb{R}$ to a point value $\{v_k\}$, closed interval $[a_k, b_k]$, or one-sided bound ($[a_k, \infty)$ or $(-\infty, b_k]$).

\subsection{Dataset and Evaluation}
\label{sec:captions}

\textbf{\corpus{} dataset.}
We construct \corpus{}, a dataset for inorganic crystals aligned with CDVAE's MP-20 splits \citep{xie2022cdvae}. Electronic band gaps and formation energies are taken from MP-20, while composition, multiplicity, symmetry, and mass density are computed directly from each structure. Additional properties are collected from Materials Project records \citep{jain2013mp}. Together, these labels span 28 condition types combining discrete chemical and symmetry constraints with physical properties. For every crystal, single-attribute requests are generated per available label alongside multi-attribute requests formed by uniformly sampling categories to build 1,383,240 training requests, 461,032 validation requests, and a held-out native test suite across all 9,046 test crystals (see Appendix~\ref{sec:corpus} for full details).

\textbf{Conditional generation benchmark.}
Built on the \corpus{} test split, we establish a general, physically verifiable evaluation protocol for conditional crystal generation, sampling conditioning queries from the test set under the \corpus{} task rules.
 Every generated crystal undergoes 200-step NequIP relaxation before instruction-following evaluation (Appendix~\ref{sec:details}). 
 Continuous properties are evaluated with fine-tuned predictors built on MatterTune \citep{kong2025mattertune} and FieldSense (manuscript in prep.), complemented by dedicated specialist evaluators (Appendix~\ref{app:evaluators}).
 Along with other SOTA predictors, we utilise them as our continuous property evaluators.
 Accounting for predictor accuracy and practical task requirements, we define a task-specific tolerance window and count a relaxed structure as a hit if its predicted property falls within this window, while discrete constraints must hold strictly to be counted.
 Across all generated samples, we report \emph{Conditional Hit Rate} as the fraction of relaxed hits, and \emph{Conditional SUN} (Con-SUN) as the fraction that both hit the target and satisfy the LeMat-GenBench criteria for uniqueness, novelty, and stability or metastability.

\section{Methods}

\subsection{Architecture}

\subsubsection{Lattice-Aware Flow Matching}

We adopt a shared periodic Transformer with lattice-aware rectified flow to generate periodic crystals across varying compositions and unit cells within one network. Each Transformer layer combines periodic rotary position embeddings with minimum-image geometric attention to capture lattice periodicity and interatomic geometry \citep{crystalite2026}. Each crystal is encoded as a continuous state $x_1=(H_1,F_1,y_1)$ comprising elemental features $H_1$, fractional coordinates $F_1$, and lattice representation $y_1$ encoding three cell lengths and three angles, represented by one token per atom slot and one global unit-cell token. Filling unused slots with a learned null-species embedding enables atom counts and chemical compositions to evolve jointly \citep{okhotin2025miad}. Between a prior sample $x_0=(H_0,F_0,y_0)$ and target crystal $x_1$, elemental features and lattice latents follow linear Euclidean paths while fractional coordinates follow shortest periodic geodesics with minimum-image displacement $\Delta F$ under the target lattice metric,
\begin{equation}
\begin{aligned}
 H_t &= (1-t)H_0 + t H_1, \;\; y_t = (1-t)y_0 + t y_1, \\
 F_t &= \mathrm{wrap}(F_0 + t\,\Delta F),
\end{aligned}
\end{equation}
for flow time $t\in[0,1]$. Given $x_t=(H_t,F_t,y_t)$ and design request $r$, the backbone predicts channel velocities $v_\theta(x_t,t;r)=\bigl(\hat v_H,\hat v_F,\hat v_y\bigr)$,
where an empty request $r=\varnothing$ recovers unconditional generation.

\subsubsection{Property Guide Module}

We decouple natural-language understanding from crystal generation by parsing
each request $r$ into typed structured constraints with an external LLM, detailed in Appendix~\ref{app:language}, and inject
global property targets into the velocity field $v_\theta(x_t,t;r)$ via shared AdaLN modulation. We organise all 28 condition types from \S\ref{sec:captions} into 19 fixed-width channels comprising 15 continuous and 4 discrete channels.

For each continuous property $j$, we encode its bounds $(l_j,u_j)$, setting $l_j=u_j$ for point targets, into a slot vector $s_j$ to handle point, interval, and one-sided constraints uniformly,
\begin{equation}
 s_j=\mathds{1}[l_j]\,\mathrm{Enc}_{\mathrm{lo}}(z(l_j))+\mathds{1}[u_j]\,\mathrm{Enc}_{\mathrm{hi}}(z(u_j))+E_{\mathrm{type}},
\end{equation}
where $z(\cdot)$ standardises numerical values and $E_{\mathrm{type}}$ identifies point, interval, lower-bound, or upper-bound targets; discrete properties map to $s_j$ through learned embeddings detailed in Appendix~\ref{app:route1}. We apply a binary mask $m_j\in\{0,1\}$ to zero unmentioned properties so partial requests leave unspecified attributes unbiased, and project $[m_1 s_1;\dots;m_{19} s_{19}]$ through a fusion multilayer perceptron (MLP) to obtain $c_{\mathrm{num}}$. Combining $c_{\mathrm{num}}$ with time embedding $e(t)$ yields the AdaLN parameters modulating both the attention and feed-forward sub-layers of each Transformer block $\ell$ (detailed in Appendix~\ref{app:model}),
\begin{equation}
\begin{aligned}
 (\gamma_\ell, \beta_\ell, \alpha_\ell) &= W_\ell\,\mathrm{SiLU}\bigl(e(t) + c_{\mathrm{num}}\bigr), \\
 \mathrm{AdaLN}_\ell(h) &= (1 + \gamma_\ell)\odot\mathrm{LN}(h) + \beta_\ell,
\end{aligned}
\end{equation}
where $\alpha_\ell$ gates the corresponding residual branch.

\subsubsection{Element Control Module}

Because global AdaLN applies identical modulation across all atom tokens and cannot control individual sites, we design an atomic-level element control module that injects chemical composition constraints via signed cross-attention.

\textbf{Element cross-attention.} To encode positive and excluded chemical constraints symmetrically, we map each element $k$ in a positive constraint to a memory token
\begin{equation}
 m_k=E_{\mathrm{el}}(z_k)+\phi(c_{z_k})+E_{\mathrm{role}}(r_k)+E_{\mathrm{n}}(n_k)+b f_k,
\end{equation}
where $z_k$ denotes the atomic species, $c_{z_k}$ its fixed elemental code, $r_k$ its constraint role, $n_k$ and $f_k$ the stoichiometric count and atomic fraction for formula constraints, and $\phi$ is an MLP. Concatenating
$\{m_k\}_{k=1}^{K}$ with a summary token $m_0$ aggregating active roles and
requested counts, we apply self-attention over $[m_0,m_1,\dots,m_K]$ to obtain
the positive memory $M_+$; when an exclusion set $B$ is present, the same
encoder maps $B$ to a negative memory $M_-$. Before each Transformer block
$\ell$, every atom token $h_i$ queries $M_+$ and $M_-$ via a shared gated
cross-attention layer, producing the updated representation $\tilde h_i$
through attractive positive and repulsive negative updates,
\begin{equation}
\begin{aligned}
 \tilde h_i &= h_i + g_\ell U_\ell\,\mathrm{Attn}_\ell(h_i, M_+) \\
            &\quad - g_\ell U_\ell\,\mathrm{Attn}_\ell(h_i, M_-),
\end{aligned}
\end{equation}
where $g_\ell$ is a learned scalar gate and $U_\ell$ is zero-initialised for
smooth conditioning onset. Each branch activates solely on atom tokens when its
constraint is present; sharing parameters across signed memories reduces
parameter overhead without degrading accuracy, as verified in
Appendix~\ref{sec:ablation}.

\textbf{Rectified species read-out.}
An open-vocabulary species head predicts a per-site distribution $p_i(e)$ spanning all species and the null slot. We mask and renormalise $p_i(e)$ over permitted species so forbidden elements in an exclusion set $B$ cannot be sampled while the null slot remains unmasked,
\begin{equation}
 \tilde p_i(e) = \frac{\mathds{1}[e \notin B]\,p_i(e)}{\sum_{e' \notin B} p_i(e')},
 \label{eq:mask}
\end{equation}
which reduces to $\tilde p_i(e)=p_i(e)$ when $B=\varnothing$. When elemental, exclusion, or count constraints are active, we convert $\tilde p_i(e)$ and the noisy feature $H_{t,i}$ into the rectified species velocity,
\begin{equation}
 \hat v_{H,i} = \frac{1}{1-t}\left(\sum_e \tilde p_i(e)\,c_e - H_{t,i}\right),
 \label{eq:velocity}
\end{equation}
anchoring continuous species evolution within the convex hull of permitted elemental codes. When a request carries no elemental, exclusion, or count constraints, we bypass this module so the trunk reverts to its native velocity head, with additional details in Appendix~\ref{app:route3}.

\subsection{Training}
\subsubsection{Pretraining}

\textbf{Data mixture.} To support both conditional inverse design and unconditional generation within one model, we train \ff{} in a single hybrid stage mixing attribute-balanced \corpus{} requests, structured property subsets, and unconditional tasks under an adjustable sampling ratio.

\textbf{Objective.} To jointly optimise continuous flow dynamics, per-site species classification, and global stoichiometry, we minimise
\begin{equation}
 \mathcal{L} = \mathcal{L}_{\mathrm{FM}} + \lambda_{\mathrm{CE}}\,\mathcal{L}_{\mathrm{CE}} + \lambda_{\mathrm{set}}\,\mathds{1}[t\ge\tfrac{1}{2}]\,\mathcal{L}_{\mathrm{set}},
 \label{eq:loss}
\end{equation}
where $\mathcal{L}_{\mathrm{FM}}$ is the channel-weighted flow-matching loss defined in Appendix Eq.~\ref{eq:fm}, $\mathcal{L}_{\mathrm{CE}}=-\frac{1}{N}\sum_i\log \tilde p_i(e_i)$ sharpens per-site species classification, and $\mathcal{L}_{\mathrm{set}}$ penalises composition violations through expected element counts $\sum_i \tilde p_i(e)$, as detailed in Appendix~\ref{sec:stream}.

\subsubsection{Post-Training}
\label{sec:posttrain}

\begin{figure*}[!t]
\centering
\includegraphics[width=\textwidth]{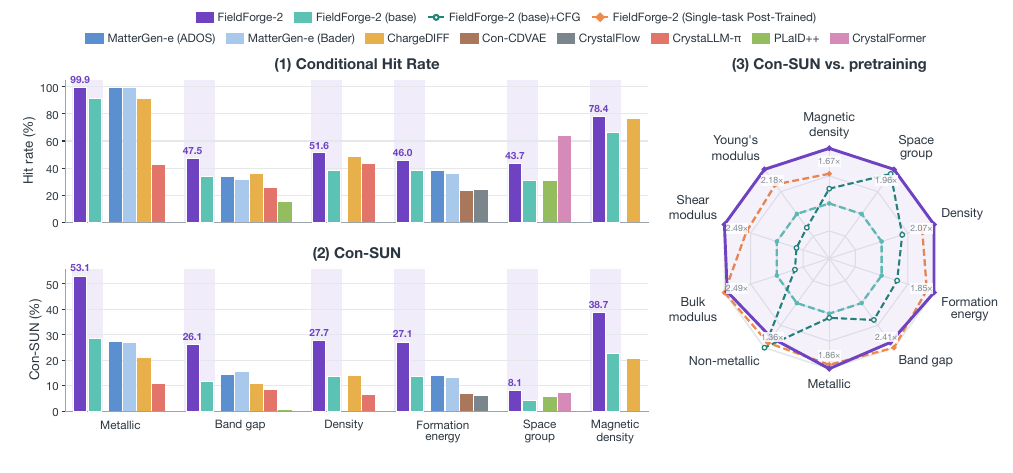}
\caption{\textbf{Conditional Generation Comparison.}
 \textbf{(1)} \emph{Conditional Hit Rate} and \textbf{(2)} \emph{Conditional SUN (Con-SUN)} across six point-target tasks, comparing \ff{} against open-source specialists trained on MP-20.
\textbf{(3)} Compared to \ff{} (base), Con-SUN gain of different enhancement strategies including CFG, joint NFT (\ff{}), and single-task NFT on 10 downstream tasks (Appendix~\ref{app:request-protocols}). The single-task curve omits space group because it lacks a matched lattice-anchored result.}
\label{fig:radar}
\end{figure*}

We adopt an online reinforcement learning stage based on DiffusionNFT
\citep{zheng2026diffusionnft} to further improve physical validity and target
adherence beyond pretraining, training jointly on mixed requests
to strengthen both conditional inverse design and de novo generation within
a single model. 

\textbf{Online preference optimisation.} In each round, we sample fresh candidates from the current model on training
requests, relax them, and screen the relaxed structures against the
MP-20 training convex hull using a separate suite of evaluators excluded from final
evaluation to prevent overfitting to the
evaluation models. For each conditional request,
we pair candidates by target-adherence margin, retaining only novel, screened
successful structures as positives and the remainder as negatives, with full
screening criteria in Appendix~\ref{app:nft}. Keeping the previous-round
velocity $v_{\mathrm{old}}$ frozen, we minimise
\begin{equation}
 \mathcal{L}_{\mathrm{NFT}}=\mathbb{E}\big[\rho\,\|v_\theta-v^{*}\|^2+(1-\rho)\,\|2v_{\mathrm{old}}-v_\theta-v^{*}\|^2\big],
\end{equation}
where $\rho=1$ marks a positive and $\rho=0$ a negative, $v_\theta$ and
$v_{\mathrm{old}}$ are evaluated at the same noised candidate $x_t$, time $t$,
and request $r$, $v^{*}$ denotes the flow-matching target, and both terms share
the channel weights of Appendix Eq.~\ref{eq:fm}, pulling $v_\theta$ toward
positives while pushing it away from negatives.

\textbf{Collapse-resistant safeguards.} To prevent the mode collapse discussed in \S\ref{sec:related}, we combine (i) a charge-neutral, near-hull quality gate with cross-round deduplication during pair selection, (ii) formula-frequency decay and batch rebalancing over formulas, lattice-geometry buckets, and single-element substitution families, and (iii) a lightweight velocity-space KL regulariser anchoring $v_\theta$ to the pretrained model alongside mixed unconditional updates (full details in Appendix~\ref{app:nft}).

\section{Experiments}

\subsection{Experimental Setup}

\textbf{Setup.} We pretrain \ff{} on \corpus{} in a single hybrid stage mixing conditional and unconditional requests to obtain \ff{} (base), followed by ten rounds of joint DiffusionNFT post-training (Appendix~\ref{app:backbone}), and evaluate the resulting unified model across 21 downstream tasks under the protocol of \S\ref{sec:captions}. For fair comparison with existing scalar-conditioned models, we additionally evaluate on point-target test queries excluding interval and one-sided bounds against the strongest open-source specialists trained on MP-20. We further evaluate \ff{} on standard MP-20 de novo generation (DNG) and crystal structure prediction (CSP) benchmarks following the protocol of LeMat-GenBench \citep{betala2026lemat} and \citet{jiao2023diffcsp}, respectively.

\textbf{Sampling.} We generate crystals by integrating the rectified-flow velocity field over a shifted time grid with coordinate anti-annealing. For conditional tasks, we support classifier-free guidance (CFG; \citealp{ho2022cfg}) to adjust conditioning strength, apply Hungarian-matched composition anchoring when a full chemical formula is specified, and apply Bravais-lattice projection on the main space-group benchmark. Full sampling formulations, schedules, and projection details are provided in Appendix~\ref{app:inference}.

\textbf{Baselines.} For conditional generation, we compare against open-source specialists trained on MP-20: MatterGen-e \citep{okuda2026mattergene}, ChargeDIFF \citep{park2026chargediff}, Con-CDVAE \citep{ye2024concdvae}, CrystalFlow \citep{luo2025crystalflow}, CrystaLLM-$\pi$ \citep{bone2025crystallmpi}, PLaID++ \citep{xu2026plaid}, CrystalFormer \citep{cao2024crystalformer}, and MatterGen \citep{zeni2025mattergen}. For CSP, we compare against DiffCSP \citep{jiao2023diffcsp}, CrystalFlow, OMatG \citep{hoellmer2025omatg}, MCFlow \citep{seong2026mcflow}, Crystalite \citep{crystalite2026}, and FieldForge \citep{fieldforgeprior}. For DNG, we compare against DiffCSP, MatterGen, Chemeleon2 \citep{park2025chemeleon2}, MCFlow, Crystalite, and FieldForge.

\subsection{Conditional Generation}

\textbf{Element-constrained tasks.}
Across all element-constrained tasks (Appendix~\ref{app:cap-comp}), \ff{} (base) exhibits strong instruction adherence. Under free generation, element-set constraints already reach 84.4\%--95.7\% hit rates, while adding inference-time composition anchoring lifts full-formula hit rates above 96\%.

\textbf{Property-guided tasks.}
Figure~\ref{fig:radar}(1)--(2) compares \ff{} against the strongest open-source specialists trained on MP-20 across six downstream tasks (Appendix~\ref{app:cap-comp}). On Con-SUN, \ff{} (base) alone already approaches or surpasses the best specialist across nearly all six tasks. After joint post-training, our unified model outperforms every specialist on \textbf{all six Con-SUN benchmarks} and achieves the highest Conditional Hit Rate on every task except space group.

\textbf{Comparison of enhancement strategies.}
Figure~\ref{fig:radar}(3) compares different enhancement strategies applied to \ff{} (base) across 10 downstream tasks. Relative to pretraining alone, inference-time CFG improves Con-SUN on several tasks but causes a sharp drop across the elastic moduli, while also reducing hit rates on most elemental constraints (Appendix~\ref{app:cap-comp}). Using the same DiffusionNFT algorithm, we further compare joint multi-property post-training against dedicated single-task fine-tuning with an equal total number of requests seen per task. With lattice anchoring, space-group Con-SUN rises from 4.10\% to 7.65\% with CFG or 8.05\% with joint post-training ($1.96\times$ the baseline).

\textbf{Multi-property tasks.}
Appendix~\ref{app:joint} evaluates \ff{} (base) across 16 multi-property combinations targeting symmetry, density, formation energy, and band gap. In 14 of 16 settings, the joint hit rate exceeds the product of the individual hit rates. For the four settings with three or four constraints, this ratio ranges from $1.57$ to $2.11$. Matched unconditional requests yield no hits in any of these four settings. The pointwise 95\% interval for the ratio includes one in the four-property setting with a 4~eV band gap.

\subsection{Structure Prediction and De Novo Generation}

\begin{table}[!t]
\centering
\caption{\textbf{CSP results on the MP-20 test split.} Match Rate ($\mathrm{MR}@k$, \%) and normalised RMSE over 1 and 20 samples per test composition. $^{\dagger}$Reproduced from released weights.}
\label{tab:csp-main}
\scriptsize
\setlength{\tabcolsep}{2.3pt}
\resizebox{\columnwidth}{!}{\begin{tabular}{lrrr}
\toprule
Model & $\mathrm{MR}@1$ & $\mathrm{MR}@20$ & $\mathrm{RMSE}@1/@20$\\
\midrule
DiffCSP & 51.49 & 77.93 & 0.063 / 0.049\\
CrystalFlow & 62.02 & 78.34 & 0.071 / 0.058\\
OMatG$^{\dagger}$ & 63.75 & 74.43 & 0.072 / 0.062\\
MCFlow-L & 64.08 & 76.08 & 0.056 / 0.038\\
Crystalite$^{\dagger}$ & 66.09 & 71.94 & 0.034 / \textbf{0.032}\\
FieldForge & \textbf{66.31} & 74.68 & \textbf{0.032} / 0.043\\
\midrule
\ff{}  & 53.56 & \textbf{79.85} & 0.132 / 0.112\\
\bottomrule
\end{tabular}}
\end{table}

\textbf{Crystal structure prediction (CSP).}
We predict 3D structures from fixed compositions in the MP-20 test set and report StructureMatcher match rate and normalised RMSE over matched structures. Without training specifically for CSP, \ff{} naturally supports
fixed-composition structure prediction via inference-time composition anchoring,
reaching a leading \textbf{79.85\%} best-of-20 match rate across the
MP-20 test crystals (Table~\ref{tab:csp-main}),
outperforming our strongest baseline, CrystalFlow, by 1.51 percentage points.
Compared with specialist CSP models,
multi-task pretraining preserves broader structural diversity, enabling higher
20-sample recovery (Appendices~\ref{app:inference} and~\ref{app:dng-csp-protocol}).

\begin{table}[!t]
\centering
\caption{\textbf{Unconditional generation on MP-20.} SUN, MSUN, and their sum (\%) under the LeMat-GenBench protocol. Details in Appendix~\ref{app:dng-csp-protocol}.}
\label{tab:dng}
\scriptsize
\setlength{\tabcolsep}{3.0pt}
\resizebox{\columnwidth}{!}{\begin{tabular}{lrrr}
\toprule
Model & SUN & MSUN & SUN+MSUN\\
\midrule
DiffCSP & 0.0 & 9.3 & 9.3 \\
MatterGen & 0.1 & 15.8 & 15.9 \\
Chemeleon2 & 0.0 & 22.3 & 22.3 \\
MCFlow-S & 0.7 & 18.9 & 19.6 \\
Crystalite & 1.2 & 23.6 & 24.8 \\
FieldForge & 2.9 & 46.6 & 49.5 \\
\midrule
\ff{} (base) & 3.00 & 35.92 & 38.92 \\
\ff{}  & \textbf{4.92} & \textbf{53.08} & \textbf{58.00} \\
\bottomrule
\end{tabular}}
\end{table}

\textbf{De novo generation (DNG).}
Following the LeMat-GenBench protocol \citep{betala2026lemat}, we sample 2,500 unconditional crystals, relax them, and report the fractions of unique, novel structures that are stable ($E_\mathrm{hull}\le 0$, SUN) or metastable ($0<E_\mathrm{hull}\le 0.1$~eV/atom, MSUN). A central question for a unified conditional generator is whether multi-task
conditioning or joint RL degrades unconditional discovery. Table~\ref{tab:dng}
shows the opposite: unifying conditional generation does not compromise
unconditional discovery, with \ff{} delivering leading DNG yields after both
pretraining and joint RL. On DNG tasks, \ff{} (base)
achieves \textbf{38.92\%} SUN+MSUN, outperforming all publicly released
pretrained crystal generators. Analogous to representation alignment in
CrystalREPA \citep{zhang2026crystalrepa}, this improvement may stem from
auxiliary physical supervision injected during multi-task conditional
pretraining. Joint DiffusionNFT post-training (\S\ref{sec:posttrain}) and optimal sampling further
raise overall yield to \textbf{58.00\%} SUN+MSUN and lift strictly stable crystals to \textbf{4.92\%} SUN.
Notably, this surpasses FieldForge by 8.5 percentage
points using the exact same unified model that leads all six conditional
benchmarks in Figure~\ref{fig:radar}, confirming that a single jointly
post-trained model can lead both conditional inverse design and de novo
discovery.

\subsection{Application-Guided Crystal Generation}
\label{sec:ood}

\ff{}'s capacity to jointly control crystal composition, symmetry, and
physical properties provides a natural foundation for application-driven
materials generation. However, practical material requirements are often
expressed in terms of desired functions rather than explicit numerical
property targets. To bridge this gap, we employ an LLM
to translate application-level descriptions into quantitative constraints
that can be directly incorporated into the generation process. For example,
given a request for a lightweight and mechanically rigid substrate for a
space telescope mirror, the LLM derives an upper bound on density and a
lower bound on Young's modulus.

We designed five tasks to assess how well generated crystals meet
the requirements of real-world applications. Each LLM proposed ten
sets of constraints per task, with 1,000 generation attempts per set.
All three LLMs shared a base prompt, with an additional brevity instruction
for eight Qwen4 responses. We reused 10,000 unconditional samples across
tasks. As sampling settings differed, Table~\ref{tab:application-main}
compares the full protocols. See Appendix~\ref{app:needs} for task descriptions
(Table~\ref{tab:application-captions}) and screening criteria.

\begin{table}[!t]
\centering
\caption{\textbf{Screening results for five applications.} Counts give the number of candidates passing both the application and phonon screens per 10,000 attempts per task. Parentheses show ratios to unconditional sampling. Bold marks the highest count in each row.}
\label{tab:application-main}
\scriptsize
\setlength{\tabcolsep}{2pt}
\resizebox{\columnwidth}{!}{\begin{tabular}{@{}lrrrr@{}}
\toprule
Task & Uncond. & GPT-6.3 & \shortstack[r]{DeepSeek\\V4.1 Flash} & \shortstack[r]{Qwen4-35B-\\A3B-FP8}\\
\midrule
Specific stiffness & 3 & \textbf{39}~(13.00$\times$) & 22~(7.33$\times$) & 14~(4.67$\times$)\\
Bulk modulus & 2 & 317~(158.50$\times$) & \textbf{678}~(339.00$\times$) & 325~(162.50$\times$)\\
Acoustic impedance & 138 & 81~(0.59$\times$) & \textbf{298}~(2.16$\times$) & 147~(1.07$\times$)\\
Epitaxial substrate & 39 & \textbf{44}~(1.13$\times$) & 16~(0.41$\times$) & 12~(0.31$\times$)\\
Auxeticity & 89 & 645~(7.25$\times$) & \textbf{723}~(8.12$\times$) & 96~(1.08$\times$)\\
\midrule
Total & 271~(1.00$\times$) & 1,126~(4.15$\times$) & \textbf{1,737}~(6.41$\times$) & 594~(2.19$\times$)\\
\bottomrule
\end{tabular}}
\end{table}

DeepSeek achieved the highest overall screening yield (3.474\%),
$6.41\times$ the unconditional yield of 0.542\%. The largest difference
was in the search for low-compressibility materials, where 678 candidates
passed both screens with DeepSeek and only two passed under unconditional
sampling. In seven of ten proposals, DeepSeek set the minimum bulk modulus
at the screening threshold of 300~GPa. GPT-6.3 chose 350~GPa in nine.
Before deduplication, elemental rhenium accounted for 54.4\% of GPT-6.3's
relaxed structures but only 8.1\% of DeepSeek's.

For acoustic matching, DeepSeek explored a wider range of densities
in combination with bulk and shear moduli, yielding 298 candidates
versus 81 for GPT-6.3. GPT-6.3 led on mirror substrates and was the only
LLM to exceed unconditional sampling for epitaxial substrates (44 vs.\
39), where the available constraints do not directly specify in-plane
lattice geometry. For auxetic crystals, DeepSeek specified only cubic
symmetry in nine of ten proposals and achieved the highest yield
($8.12\times$ the unconditional yield).

\subsection{Ablation Studies}

To isolate the contribution of each architectural and training component, Tables~\ref{tab:ablation-arch} and~\ref{tab:ablation-rl} ablate individual design choices across four representative tasks spanning elemental constraints, symmetry, and physical properties: exact element set, space group, and band gap of nonmetals, paired with primitive-cell formula in Table~\ref{tab:ablation-arch} and mass density in Table~\ref{tab:ablation-rl}. Because pretraining ablations primarily probe elemental-control modules and losses whereas post-training jointly optimises instruction adherence alongside thermodynamic stability and novelty, we evaluate the two stages by Conditional Hit Rate and Con-SUN, respectively.

\begin{table}[!t]
\centering
\caption{\textbf{Architecture and pretraining-loss ablations.} Conditional Hit Rate (\%) under the \corpus{} evaluation protocol; indented rows show percentage-point changes relative to \ff{} (base). Full results in Appendix~\ref{sec:ablation}. All models use lattice anchoring on 500 matched space-group requests.}
\label{tab:ablation-arch}
\scriptsize
\setlength{\tabcolsep}{2.2pt}
\renewcommand{\arraystretch}{0.95}
\resizebox{\columnwidth}{!}{\begin{tabular}{lrrrr}
\toprule
Variant & Exact elem. & Prim.\ formula & Space grp. & Band gap\\
\midrule
\textbf{\ff{} (base)} & 85.8 & \textbf{68.6} & \textbf{32.8} & \textbf{33.7}\\
\quad CrossAttention $\to$ AdaLN & $\mathbf{+3.2}$ & $-8.8$ & $-3.4$ & $-0.1$\\
\quad $-\,\mathcal{L}_{\mathrm{CE}}$ & $-18.0$ & $-0.4$ & $-6.4$ & $-3.9$\\
\quad $-\,\mathcal{L}_{\mathrm{set}}$ & $-17.8$ & $-18.8$ & $-3.2$ & $-0.5$\\
\bottomrule
\end{tabular}}
\end{table}

\textbf{Architecture and pretraining ablations.}
Table~\ref{tab:ablation-arch} evaluates each discrete conditioning component and auxiliary loss trained from scratch. Routing elemental constraints through global AdaLN instead of per-site cross-attention preserves exact-set hits but sharply degrades primitive-cell formula adherence, with mild regressions on symmetry and band gap, which confirms that site-resolved conditioning is essential for stoichiometry control. Removing the per-site species cross-entropy ($\mathcal{L}_{\mathrm{CE}}$) degrades hit rates uniformly across all four tasks, whereas omitting the composition-level set loss ($\mathcal{L}_{\mathrm{set}}$) severely impairs elemental and formula adherence while exerting a much smaller effect on symmetry and band gap.

\begin{table}[!h]
\centering
\caption{\textbf{Post-training ablations.} Con-SUN (\%) under the \corpus{} evaluation protocol; indented rows show percentage-point changes relative to \ff{}. Full results in Appendix~\ref{app:ablation-post}. Space group uses free lattices.}
\label{tab:ablation-rl}
\scriptsize
\setlength{\tabcolsep}{2.2pt}
\renewcommand{\arraystretch}{0.95}
\resizebox{\columnwidth}{!}{\begin{tabular}{lrrrr}
\toprule
Variant & Exact elem. & Density & Space grp. & Band gap\\
\midrule
\ff{} (base) & 20.15 & 16.10 & 4.85 & 11.60\\
\textbf{\ff{}} & \textbf{23.40} & \textbf{33.25} & \textbf{8.15} & \textbf{26.10}\\
\quad Single round & $-2.30$ & $-12.25$ & $-2.50$ & $-10.80$\\
\quad Frozen backbone & $-6.15$ & $-8.40$ & $-1.35$ & $-7.80$\\
\quad $-$ Quality gate & $-0.05$ & $-7.50$ & $-2.10$ & $-6.70$\\
\bottomrule
\end{tabular}}
\end{table}

\textbf{Post-training ablations.}
Table~\ref{tab:ablation-rl} ablates core components of our post-training pipeline. Replacing multi-round online updates with an equal-step single-round update, or freezing the flow backbone to update only the conditioning modules, markedly degrades performance across all four tasks, most notably on physical properties. 
Removing the quality gate also causes a marked degradation in generation quality. Detailed ablation results across all tasks are provided in Appendices~\ref{sec:ablation} and~\ref{app:ablation-post}. 

\section{Conclusions}

We introduced \ff{}, a flow-based model for multi-task crystal inverse design, trained via a
mixed pretraining and post-training process, together with a
standardised, physically verifiable benchmark across diverse inverse-design
tasks. Our single model matches or surpasses specialist models on multi-property
inverse design while delivering strong performance on crystal structure
prediction and de novo generation.

\textbf{Limitations.} First, \ff{} is trained on MP-20 only; extending the
corpus to larger and more diverse crystal datasets is a promising route to
further improve the model. Second, our benchmark relies on fine-tuned MLIPs and
property predictors, whose accuracy is bounded by the amount of labelled data
available for fine-tuning.

\textbf{Future work.} Large language models have shown remarkable
capabilities across AI for Science. Because \ff{} can natively accept 
multi-property chemical and physical constraints through a natural-language
interface, it is naturally suited as the generative backbone for agentic, closed-loop next-generation crystal discovery.

\section*{AI Disclosure Statement}
Large language models generated the English requests of the corpus and parse
requests at inference, as described in the method. GPT reviewed a sample of
fact--caption pairs (Appendix~\ref{sec:corpus}). Generative AI also
assisted with literature search, drafting, figure generation, and reconciling
reported numbers with archived evaluation records.

\section*{Impact Statement}
Text-guided generation can let materials researchers explore alternatives
before committing electronic-structure or synthesis budgets. Errors in parsing
a request or in proxy property estimates can direct that budget to the wrong
candidates. We report full-attempt denominators, proxy status and
uncertainty to make this trade-off visible.

\bibliography{references}
\bibliographystyle{icml2027}

\appendix
\onecolumn
\raggedbottom
\bookmark[dest=Doc-Start,level=0]{Main Paper}
\bookmark[dest=section.1,level=1]{1. Introduction}
\bookmark[dest=section.2,level=1]{2. Related Work}
\bookmark[dest=section.3,level=1]{3. Problem Formulation}
\bookmark[dest=section.4,level=1]{4. Methods}
\bookmark[dest=section.5,level=1]{5. Experiments}
\bookmark[dest=section.6,level=1]{6. Conclusions}
\bookmark[dest=appendix.A,level=0]{Appendices}
\bookmark[dest=appendix.A,level=1]{A. Model, Training, and Inference Details}
\bookmark[dest=appendix.B,level=1]{B. MP20-Instructions Dataset and Benchmarks}
\bookmark[dest=appendix.C,level=1]{C. Results and Ablation Studies}
\bookmark[dest=appendix.D,level=1]{D. Language Interface and Application Analysis}

\section*{Appendices}
{\footnotesize
\setlength{\tabcolsep}{5pt}
\renewcommand{\arraystretch}{0.96}
\begin{tabular*}{\textwidth}{@{\extracolsep{\fill}}lrlr@{}}
\toprule
\textbf{Architecture \& Benchmarks} & Page & \textbf{Results \& Applications} & Page\\
\midrule
\hyperref[app:backbone]{\ref*{app:backbone}.\ Model, Training, and Inference Details} & \pageref{app:backbone} & \hyperref[app:results]{\ref*{app:results}.\ Results and Ablation Studies} & \pageref{app:results}\\
\hyperref[app:benchmarks]{\ref*{app:benchmarks}.\ \corpus{} Dataset and Benchmarks} & \pageref{app:benchmarks} & \hyperref[app:language]{\ref*{app:language}.\ Language Interface \& Application Analysis} & \pageref{app:language}\\
\bottomrule
\end{tabular*}}
\vspace{2pt}

\section{Model, Training, and Inference Details}
\label{app:backbone}

\subsection{Model Architecture}
\label{app:model}\label{app:route1}\label{app:route3}

Table~\ref{tab:model-hparams} summarises the model architecture configuration of \ff{}.

\begin{table}[H]
\centering
\caption{\textbf{Model architecture configuration of \ff{}.}}
\label{tab:model-hparams}
\footnotesize
\setlength{\tabcolsep}{4.5pt}
\renewcommand{\arraystretch}{0.88}
\begin{tabular*}{\textwidth}{@{\extracolsep{\fill}}ll@{\hspace{16pt}}ll@{}}
\toprule
\multicolumn{2}{l}{\emph{Crystal-flow trunk}} & \multicolumn{2}{l}{\emph{Property Guide \& Element Control}}\\
\midrule
Total parameters & 89.29M & Continuous property channels & 15\\
Trunk parameters & 67M & Discrete property channels & 4\\
Transformer width $d$ & 512 & Channel width $d_{\mathrm{prop}}$ & 128\\
Layers / heads & 14 / 16 & Continuous RBFs & 32 on $[-5, 5]$\\
Feed-forward width & 2,048 (GELU) & Metallic threshold $\tau_{\mathrm{gap}}$ & $0.05\text{ eV}$\\
Block & AdaLN-zero + sandwich norm & Non-magnetic threshold $\tau_{\mathrm{mag}}$ & $0.001\,\mu_{\mathrm{B}}\text{\AA}^{-3}$\\
Atom tokenisation & continuous, PCA $d_H = 16$ & Fusion MLP dimensions & $2432 \to 512 \to 512$\\
Coordinate encoding & rotary (3D, dyadic) & Max element memory & $32 + 1$ ($m_0$)\\
GEM & shared across layers & Memory self-attn.\ & 2 layers / 8 heads (shared)\\
Edge-bias dims & 256 hid., 12 freq., 32 RBF & Gated cross-attn.\ & 14 layers / 8 heads (shared)\\
Max atoms per cell & $20 + 1$ cell token & Species read-out & open-vocab $+$ exclusion mask\\
Variable atom count & null species & Read-out precision & fp32\\
\bottomrule
\end{tabular*}
\end{table}

\textbf{Crystal state and velocity network.}
Building on the periodic flow backbone of FieldForge \citep{fieldforgeprior}, the network predicts a conditional velocity $v_\theta(x_t, t; r)$ for each state channel given a noisy crystal $x_t$, time $t$, and structured request $r$. A structure with $n \le 20$ atoms is represented by $x = (H, F, y)$, collecting continuous atom-type features $H \in \mathbb{R}^{N \times 16}$, fractional coordinates $F \in [0, 1)^{N \times 3}$, and a six-dimensional lattice representation $y \in \mathbb{R}^6$ specifying the three edge lengths and three inter-axial angles. The token sequence comprises $N=20$ atom slots plus one global cell token. Each chemical element is represented by a 16-dimensional PCA descriptor; at decoding, predicted type vectors snap to their nearest prototype by cosine similarity, allowing atom species to evolve under continuous flow matching.

\textbf{Variable atom counts.}
Rather than fixing atom counts before sampling, every crystal is padded to $N=20$ slots whose vacant entries are assigned a learnable unit-norm null prototype $c_\varnothing$ \citep{okhotin2025miad} paired with random fractional positions. During training, species regression spans all $N$ slots while coordinate regression applies solely to occupied atoms; at inference, slots decoded as null are dropped so composition and atom count emerge together.

\textbf{Periodic Transformer trunk and geometric attention.}
The trunk stacks 14 pre-norm diffusion Transformer (DiT) blocks with sandwich normalisation to keep activation scales steady across long schedules. Each attention head pairs periodic rotary position embeddings (RoPE; \citealp{su2024roformer}) with the Geometry Enhancement Module (GEM; \citealp{crystalite2026}):
\begin{equation}
 \mathrm{Attn}_i(Q, K, V)
 \;=\;
 \sum_{j} \mathrm{softmax}_j\!\left(
   \frac{q_i^{\top} R_{ij}\, k_j}{\sqrt{d_h}} + (B_{\mathrm{GEM}})_{ij}
 \right) v_j,
\end{equation}
with query, key, and value projections $q_i, k_j, v_j$ of head width $d_h$. Atom--atom pairs apply relative periodic rotation $R_{ij} = R(f_i)^\top R(f_j)$ across dyadic $2\pi$ harmonics, while cell-token pairs take $R_{ij} = I$; $(B_{\mathrm{GEM}})_{ij}$ supplies lattice-aware pairwise geometric biases.

\textbf{Conditioning details.}
The Property Guide Module encodes continuous properties across 15 continuous channels and symmetry, primitive-cell site count, species count, and magnetic order across 4 discrete channels, while binary metallicity and non-magnetic flags map onto band-gap and magnetisation bounds via $\tau_{\mathrm{gap}}$ and $\tau_{\mathrm{mag}}$. In each DiT block $\ell$, the shared projection maps $\mathrm{SiLU}(e(t)+c_{\mathrm{num}})$ into six modulation vectors, namely shift, scale, and residual-gate triples $(\beta_{\ell,1},\gamma_{\ell,1},\alpha_{\ell,1})$ for self-attention and $(\beta_{\ell,2},\gamma_{\ell,2},\alpha_{\ell,2})$ for the feed-forward MLP, which are broadcast across all $N+1$ tokens.

\begin{algorithm}[H]
\caption{Forward Velocity Evaluation of \ff{}}
\footnotesize
\begin{algorithmic}[1]
\REQUIRE Noisy state $x_t = (H_t, F_t, y_t)$, flow time $t$, structured request $r$
\STATE $c \leftarrow e(t) + \mathrm{PropGuide}(r)$, \quad $(M_+, M_-) \leftarrow \mathrm{ElemMem}(r)$
\STATE $h^{(0)} \leftarrow \mathrm{Embed}(H_t, F_t, y_t)$, \quad $B_{\mathrm{GEM}} \leftarrow \mathrm{GEM}(F_t, y_t)$
\FOR{$\ell = 1, \dots, L$}
  \STATE $h_{1:N}^{(\ell-1)} \leftarrow h_{1:N}^{(\ell-1)} + g_\ell U_\ell\bigl(\mathrm{CrossAttention}_\ell(h_{1:N}^{(\ell-1)}, M_+) - \mathrm{CrossAttention}_\ell(h_{1:N}^{(\ell-1)}, M_-)\bigr)$
  \STATE $(\beta_{\ell,1}, \gamma_{\ell,1}, \alpha_{\ell,1}, \beta_{\ell,2}, \gamma_{\ell,2}, \alpha_{\ell,2}) \leftarrow W_\ell\,\mathrm{SiLU}(c)$
  \STATE $h^{(\ell)} \leftarrow \mathrm{DiTBlock}_\ell\!\left(h^{(\ell-1)},\, \{\beta_{\ell,m}, \gamma_{\ell,m}, \alpha_{\ell,m}\}_{m=1}^{2},\, R(F_t),\, B_{\mathrm{GEM}}\right)$
\ENDFOR
\STATE $(\hat v_H, \hat v_F, \hat v_y) \leftarrow \mathrm{VelHeads}(h^{(L)})$
\STATE $p_i \leftarrow \mathrm{softmax}\!\bigl(W_{\mathrm{vocab}} h_i^{(L)}\bigr)$, \quad $\tilde p_i(e) \leftarrow \mathds{1}[e \notin B]\, p_i(e) \,\big/\, \sum_{e' \notin B} p_i(e')$
\IF{element, exclusion, or count constraints active}
  \STATE $\hat v_{H,i} \leftarrow \tfrac{1}{1-t}\!\left(\sum_{e} \tilde p_i(e)\, c_e - H_{t,i}\right)$
\ENDIF
\STATE \textbf{return} $(\hat v_H, \hat v_F, \hat v_y)$, $\tilde p$
\end{algorithmic}
\end{algorithm}

\subsection{Pretraining}
\label{sec:stream}

Table~\ref{tab:pt-hparams} summarises the single-stage hybrid pretraining configuration and compute cost.

\begin{table}[H]
\centering
\caption{\textbf{Pretraining configuration and compute cost.}}
\label{tab:pt-hparams}
\footnotesize
\setlength{\tabcolsep}{4.5pt}
\renewcommand{\arraystretch}{0.96}
\begin{tabular*}{\textwidth}{@{\extracolsep{\fill}}ll@{\hspace{16pt}}ll@{}}
\toprule
\multicolumn{2}{l}{\emph{Optimisation \& compute}} & \multicolumn{2}{l}{\emph{Flow objective \& data mix}}\\
\midrule
Initialisation & random & Time distribution & $\mathrm{LogitNormal}(0, 1)$\\
Training steps & $1.5 \times 10^6$ & Flow weights $(\lambda_H, \lambda_F, \lambda_y)$ & $(2, 50, 20)$\\
Global batch size & 128 & Auxiliary weights $(\lambda_{\mathrm{CE}}, \lambda_{\mathrm{set}})$ & $(1.0, 0.5)$\\
Optimiser & AdamW $(0.9, 0.95)$, wd $10^{-2}$ & Set-loss onset & $t \ge 0.5$\\
Learning rate (trunk / head) & $2\times 10^{-4}$ / $3\times 10^{-4}$ & Bridge noise $(\eta_H, \eta_F, \eta_y)$ & $(0.05, 0.20, 0.40)$\\
LR schedule & 2,000 warmup, cosine & Coordinate path & lattice-metric torus\\
Precision / EMA & bf16 / 0.9999 & Lattice normalisation & per-channel $z$-score\\
Gradient clip norm & 1.0 & Mix: \corpus{} requests & 54.0\%\\
Hardware & $1 \times 72\text{ GB GPU}$ & Mix: property subsets & 22.5\%\\
Wall-clock / step time & $\sim 29\text{ GPU-h}$ / $65.7\text{ ms}$ & Mix: stratified non-metal gap & 10.0\%\\
Peak VRAM & $3.6\text{ GB}$ & Mix: unconditional ($r=\varnothing$) & 13.5\%\\
\bottomrule
\end{tabular*}
\end{table}

\textbf{Flow-matching objective.}
Between prior draws $H_0, y_0 \sim \mathcal{N}(0, I)$, $F_0 \sim \mathcal{U}[0,1)^{N\times 3}$ and target crystal $x_1 = (H_1, F_1, y_1)$, $H_t$ and $y_t$ follow linear Euclidean interpolants while fractional coordinates follow the shortest periodic geodesic under the target metric $G = L_1 L_1^\top$:
\begin{equation}
\begin{aligned}
 \Delta_i &= \operatorname*{arg\,min}_{\delta \in F_{1,i} - F_{0,i} + \mathbb{Z}^3} \delta^\top G \delta, \\[2pt]
 F_t &= \mathrm{wrap}\!\left(F_0 + t\,\Delta\right), \qquad
 v_F^{*} = \Delta - \bar{\Delta},
\end{aligned}
 \label{eq:path}
\end{equation}
where $\bar{\Delta}$ removes global centre-of-mass translation across occupied sites. During pretraining, we add bridge noise $\sigma_c(t) = 4\eta_c\,t(1-t)/\sqrt{K}$ ($K=150$, scales $\eta_c$ in Table~\ref{tab:pt-hparams}) with $\varepsilon_c \sim \mathcal{N}(0, I)$ to each interpolant. With channel masks $m_c$ (real atoms only for $F$, all tokens for $H$ and $y$), the flow-matching loss is
\begin{equation}
 \mathcal{L}_{\mathrm{FM}}
 \;=\;
 \sum_{c \in \{H, F, y\}}
 \lambda_c \, \bigl\| m_c \odot (\hat v_c - v_c^{*}) \bigr\|_2^2,
 \label{eq:fm}
\end{equation}
with lattice error evaluated on the implied clean cell $\hat y_1 = y_t + (1 - t)\hat v_y$ in volume-normalised lengths and radians.

\textbf{Set-level composition loss.}
Let $n_e = \sum_{i=1}^{N} \tilde p_i(e)$ be the expected count of species $e$ and $n = \sum_{e \neq \varnothing} n_e$ the expected atom count. For a requested species set $S$, stoichiometry $\{f_e\}$, or integer count target $k$, the auxiliary term $\mathcal{L}_{\mathrm{set}}$ in Eq.~\ref{eq:loss} sums the active constraint penalties $\mathcal{K}(r)$:
\begin{equation}
\begin{aligned}
 &\ell_{\mathrm{req}} = \sum_{e \in S} \bigl[1 - n_e\bigr]_+,
 &\qquad&
 \ell_{\mathrm{allow}} = n - \sum_{e \in S} n_e, \\[4pt]
 &\ell_{\mathrm{exact}} = \ell_{\mathrm{allow}} + \ell_{\mathrm{req}},
 &\qquad&
 \ell_{\mathrm{formula}} = \ell_{\mathrm{allow}} + \min_{m} \sum_{e \in S} \bigl|n_e - m f_e\bigr|, \\[4pt]
 &\ell_{\mathrm{sites}=k} = |n - k|,
 &\qquad&
 \ell_{\mathrm{species}=k} = \left|\, \sum_{e \neq \varnothing} \!\Bigl(1 - \prod_{i=1}^{N}\bigl(1 - \tilde p_i(e)\bigr)\Bigr) - k \,\right|, \\[5pt]
 &\mathcal{L}_{\mathrm{set}} = \sum_{\kappa \in \mathcal{K}(r)} \ell_\kappa(\tilde p),
\end{aligned}
\end{equation}
where $m$ ranges over cell-feasible integer multiples ($m=1$ for primitive-cell formulas).

\begin{algorithm}[H]
\caption{Single-Stage Hybrid Pretraining}
\label{alg:pretrain}
\footnotesize
\begin{algorithmic}[1]
\REQUIRE Crystal dataset $\mathcal{D}$, request corpus \corpus{}, steps $T$, batch size $B$
\STATE Initialise $\theta$ randomly, \quad $\bar\theta \leftarrow \theta$
\FOR{$s = 1, \dots, T$}
  \STATE Sample mini-batch $\{(x_1^{(b)}, r^{(b)})\}_{b=1}^{B}$ from the hybrid mixture
  \STATE Draw $t \sim \mathrm{LogitNormal}(0,1)$, \quad $H_0, y_0, \varepsilon_H, \varepsilon_F, \varepsilon_y \sim \mathcal{N}(0,I)$, \quad $F_0 \sim \mathcal{U}[0,1)^{N\times 3}$
  \STATE $\Delta_i \leftarrow \arg\min_{\delta \in F_{1,i} - F_{0,i} + \mathbb{Z}^3} \delta^\top (L_1 L_1^\top)\,\delta$
  \STATE $H_t \leftarrow (1-t)H_0 + t H_1 + \sigma_H(t)\varepsilon_H$, \quad $y_t \leftarrow (1-t)y_0 + t y_1 + \sigma_y(t)\varepsilon_y$, \quad $F_t \leftarrow \mathrm{wrap}\bigl(F_0 + t\Delta + \sigma_F(t)\varepsilon_F\bigr)$
  \STATE $v_H^{*} \leftarrow H_1 - H_0$, \quad $v_y^{*} \leftarrow y_1 - y_0$, \quad $v_F^{*} \leftarrow \Delta - \bar\Delta$
  \STATE $(\hat v_H, \hat v_F, \hat v_y),\, \tilde p \leftarrow \mathrm{Forward}_\theta(H_t, F_t, y_t, t, r)$
  \STATE $\mathcal{L}_{\mathrm{FM}} \leftarrow \sum_{c \in \{H, F, y\}} \lambda_c\,\bigl\|m_c \odot (\hat v_c - v_c^{*})\bigr\|_2^2$
  \STATE $\mathcal{L}_{\mathrm{CE}} \leftarrow -\tfrac{1}{N}\sum_{i=1}^{N} \log \tilde p_i(e_i)$, \quad $\mathcal{L}_{\mathrm{set}} \leftarrow \sum_{\kappa \in \mathcal{K}(r)} \ell_\kappa(\tilde p)$
  \STATE $\mathcal{L} \leftarrow \mathcal{L}_{\mathrm{FM}} + \lambda_{\mathrm{CE}}\,\mathcal{L}_{\mathrm{CE}} + \lambda_{\mathrm{set}}\,\mathds{1}[t \ge \tfrac12]\,\mathcal{L}_{\mathrm{set}}$
  \STATE $\theta \leftarrow \mathrm{AdamW}\!\left(\theta,\, \nabla_\theta \mathcal{L}\right)$, \quad $\bar\theta \leftarrow \gamma\,\bar\theta + (1 - \gamma)\,\theta$
\ENDFOR
\STATE \textbf{return} $\bar\theta$
\end{algorithmic}
\end{algorithm}

\subsection{Post-Training}
\label{app:nft}

Table~\ref{tab:posttrain-hparams} summarises the online joint DiffusionNFT post-training configuration.

\begin{table}[H]
\centering
\caption{\textbf{Online joint DiffusionNFT post-training configuration.}}
\label{tab:posttrain-hparams}
\footnotesize
\setlength{\tabcolsep}{10pt}
\renewcommand{\arraystretch}{0.96}
\begin{tabular}{@{}ll@{}}
\toprule
Parameter & Value\\
\midrule
Trainable parameters & full model\\
Online rounds $R$ & 10\\
Steps per round $U$ & 200\\
Optimiser & AdamW\\
Learning rate & $2 \times 10^{-5}$\\
Gradient clip norm & 1.0\\
Retention weight $\beta_{\mathrm{ret}}$ & 0.05\\
Task groups $\mathcal{G}$ & 13 cond.\ $+$ uncond.\\
Cond.\ rollouts (each) & $96 \times 8$\\
Uncond.\ rollouts & 1,024\\
NFT batch size & 168 cond.\ $+$ 24 uncond.\\
Replay batch size & 33\\
Noise draws & 2\\
Max pair reuse factor & 2\\
Frequency decay $(\eta_1, \eta_2)$ & $(0.095, 0.125)$\\
Quality gate & $q \le 0.1$, $E_{\mathrm{hull}} \le 0.10$~eV/atom\\
StructureMatcher $\mathcal{M}$ & $\{(0.2, 0.3, 5^\circ),\, (0.1, 0.15, 3^\circ)\}$\\
RL relaxer \& judges & Table~\ref{tab:judge-comparison}\\
\bottomrule
\end{tabular}
\end{table}

Algorithm~\ref{alg:posttrain} presents the complete workflow of our online joint post-training procedure built on DiffusionNFT. To avoid reward hacking against the evaluation MLIPs, we use training-side evaluators that are strictly independent from the evaluation suite (Table~\ref{tab:judge-comparison}).

\textbf{Task groups and candidate scores.}
Post-training spans 13 conditional groups $\mathcal{G}$ alongside the unconditional group $\varnothing$. These consist of the property groups listed in Table~\ref{tab:posttrain-reward-params}, with band gap split into $0$, $[0.5, 3]$, and $>3$~eV, and three element-constraint groups covering required elements, excluded elements, and exact element sets. Each conditional request $r$ takes its target $y^{*}(r)$ from an MP-20 training set and is sampled evenly across the strata $\sigma(r)$ in Table~\ref{tab:posttrain-reward-params}. For each relaxed candidate $\tilde x$, we record its training-side hull distance $E_{\mathrm{hull}}(\tilde x)$, predicted property $\hat y_g(\tilde x)$, charge-neutrality residual $q(\tilde x) \ge 0$, and reduced formula $f(\tilde x)$. The per-group reward parameters in Table~\ref{tab:posttrain-reward-params} are designed according to the natural physical scale of each property.

\begin{table}[H]
\centering
\caption{\textbf{Per-group scoring and pairing parameters of online joint DiffusionNFT.} The scale $s_g$ uses the target $y^{*}$; $a_{\min}$ and $E_{\max}$ are the minimum adherence and maximum $E_{\mathrm{hull}}$ of a winner before the gate (--: none); $h_g$, $\tau_g$ and $E_{\max}$ are in eV/atom.}
\label{tab:posttrain-reward-params}
\footnotesize
\setlength{\tabcolsep}{3pt}
\renewcommand{\arraystretch}{0.96}
\begin{tabular*}{\textwidth}{@{\extracolsep{\fill}}llrrrrrrr@{}}
\toprule
Task group $g$ & Scale $s_g(y^{*})$ & $a_{\min}$ & $E_{\max}$ & Floor $\gamma_g$ & Margin $h_g$ & Decay $\tau_g$ & Adv.\ $\Delta_g$ & Cap $C_g$\\
\midrule
Density & $0.05\,y^{*}$ & 0.12 & 0.14 & 0.25 & 0.055 & 0.085 & 0.17 & 6\\
Magnetic density & $\max(0.01, 0.2\,y^{*})$; $0.002$ if $y^{*} \le 0.001$ & 0.12 & 0.12 & 0.32 & 0.060 & 0.085 & 0.16 & 5\\
Young's modulus & $0.125\,y^{*}$ & 0.12 & -- & 0.40 & 0.080 & 0.100 & 0.17 & 5\\
Shear modulus & $0.125\,y^{*}$ & 0.12 & -- & 0.43 & 0.080 & 0.100 & 0.17 & 5\\
Formation energy & $0.15$~eV/atom & 0.12 & -- & 0.50 & 0.100 & 0.100 & 0.22 & 10\\
Bulk modulus & $0.15\,y^{*}$ & 0.12 & -- & 0.50 & 0.100 & 0.100 & 0.22 & 8\\
Band gap (each range) & $0.45$~eV & 0.12 & 0.16 & 0.56 & 0.080 & 0.100 & 0.17 & 4\\
Space group & $a_g = 1$ ($0.01$~\AA{}), $0.32$ ($0.1$~\AA{}), else $0$ & 0.60 & 0.10 & 0.65 & 0.080 & 0.090 & 0.18 & 3\\
\midrule
\multicolumn{9}{@{}p{\dimexpr\textwidth-2pt\relax}@{}}{\emph{Strata $\sigma$:} band gap $y^{*} < 1$, $1 \le y^{*} < 3$, $y^{*} \ge 3$~eV; magnetic density $y^{*} \le 0.001$ or $> 0.001$~$\mu_B$/\AA$^3$; one stratum otherwise.}\\
\bottomrule
\end{tabular*}
\end{table}

For property groups, we score each candidate's target adherence $a_g(\tilde x, r)$ and combined utility $u_g(\tilde x, r)$ as
\begin{equation}
 a_g(\tilde x, r) = \exp\!\bigl(-|\hat y_g(\tilde x) - y^{*}(r)| / s_g(y^{*})\bigr), \qquad
 u_g(\tilde x, r) = a_g(\tilde x, r)\Bigl(\gamma_g + (1-\gamma_g)\exp\!\bigl(-\max(0, E_{\mathrm{hull}}(\tilde x) - h_g)/\tau_g\bigr)\Bigr),
 \label{eq:posttrain-utility}
\end{equation}
where $s_g$ is the error scale, $h_g$ is the hull margin, $\tau_g$ is the decay length, and $\gamma_g$ is the share of adherence retained by an unstable candidate.

\textbf{Preference pairs with frequency decay.}
Pairs are formed strictly among the eight candidates of the same request. To keep common formulas from dominating updates, each winner candidate's utility is discounted by its formula frequency:
\begin{equation}
 \tilde u_g(\tilde x, r) = u_g(\tilde x, r)\,\exp\!\Bigl(-\eta_1 \ln\!\bigl(1 + [n_g(\sigma, f) - C_g]_+/C_g\bigr) - \eta_2 \ln\!\bigl(1 + H(g, \sigma, f)/C_g\bigr)\Bigr),
 \label{eq:pair-decay}
\end{equation}
where $\sigma = \sigma(r)$ and $f = f(\tilde x)$. Here $n_g(\sigma, f)$ counts scored candidates with stratum $\sigma$ and formula $f$ in the current rollout, $H(g, \sigma, f)$ counts accepted positives in earlier rounds and rollouts, $C_g$ is the per-rollout winner cap per stratum and formula, and $\eta_1, \eta_2$ control the two discount rates. Marking the winner and loser with superscripts $+$ and $-$, a valid pair requires $a_g^{+} \ge a_g^{-}$ and $\tilde u_g^{+} - u_g^{-} \ge \Delta_g$ for minimum margin $\Delta_g$; frequency decay only filters out winners and never demotes a candidate into a loser. For the three element-constraint groups, adherence is binary: the winner is the stable satisfying candidate with the lowest $E_{\mathrm{hull}}$, and the loser is the violating candidate whose $E_{\mathrm{hull}}$ is closest to the winner, falling back to an unstable candidate only if none violates the constraint.

\textbf{Quality gate and structural archive.}
A shared archive $\mathcal{A}$ stores all MP-20 training structures together with every positive accepted across all groups and rounds. A candidate winner $\tilde x^{+}$ passes the quality gate only if it is charge-balanced with $q(\tilde x^{+}) \le 0.1$, near-hull with $E_{\mathrm{hull}}(\tilde x^{+}) \le 0.10$~eV/atom, and structurally distinct from every archived structure $z \in \mathcal{A}$ sharing the same reduced formula $f(\tilde x^{+})$ in both matching directions under both primitive-cell, volume-scaled, element-preserving StructureMatcher tolerances $\mathcal{M}$ in Table~\ref{tab:posttrain-hparams}. Accepted positives are added to $\mathcal{A}$ immediately, while distinct polymorphs of the same formula remain eligible.

\textbf{Unconditional group.}
Unconditional samples are labelled directly. A sample is accepted as a positive if it passes the LeMat-GenBench validity check in Appendix~\ref{app:dng-csp-protocol}, satisfies $E_{\mathrm{hull}} \le 0.10$~eV/atom, matches no MP-20 training structure, achieves the lowest $E_{\mathrm{hull}}$ among mutually matching rollout samples with at most three kept per formula, and passes the quality gate. Invalid, unstable, or training-matched samples form the negative pool. Letting $\bar p$ be the empirical positive rate of the rollout, positives and negatives receive standardised weights $\rho_{\pm} = \tfrac12 + \tfrac12\,\mathrm{clip}\bigl((\mathds{1}_{\pm} - \bar p)/\sqrt{\bar p(1 - \bar p)}, -1, 1\bigr)$.

\textbf{Rebalancing and batch quotas.}
Within each group, we downweight positives belonging to repeated formulas, crowded geometry buckets, or crowded substitution families:
\begin{equation}
 \pi_i \;\propto\; \frac{\mu\bigl(f(\tilde x_i)\bigr)}{\mathrm{freq}\bigl(f(\tilde x_i)\bigr)\,\sqrt{\mathrm{cnt}\bigl(b(\tilde x_i)\bigr)}},
 \qquad
 \mu(f) = \Bigl(\max\bigl(\{1\} \cup \{m(\kappa) : \kappa \in \mathcal{T}(f)\}\bigr)\Bigr)^{-1/2},
 \label{eq:family-reweight}
\end{equation}
where $\pi_i$ is the sampling probability of the $i$-th positive $\tilde x_i$, $\mathrm{freq}(f)$ counts positives with formula $f$, and $\mathrm{cnt}(b)$ counts positives in the same coarse geometry bucket $b(\tilde x)$ determined by site count and sorted lattice-length ratios. For formulas with three or more elements, $\mathcal{T}(f)$ contains all single-element wildcard templates and $m(\kappa)$ counts distinct formulas sharing template $\kappa$; otherwise $\mathcal{T}(f) = \emptyset$. Each step draws $m_g$ pairs per conditional group and 24 unconditional rows, capping each pair's reuse at $L_g = \lceil 2 N_g / |\mathcal{P}_g| \rceil$ times per round for round quota $N_g$ and positive pool $\mathcal{P}_g$.

\textbf{Update.}
Each training row consists of a crystal $x_1$, a request $r$, and an optimality weight $\rho$, taking $1$ for a winner, $0$ for a loser, and $\rho_{\pm}$ for unconditional samples. Constructing $x_t$, $t$, and target velocity $v^{*}$ as in pretraining (Eq.~\ref{eq:path}), let $v_\theta$ and $v_{\mathrm{old}}$ denote the velocities predicted by the current model $\theta$ and the round's frozen rollout policy $\theta_{\mathrm{old}}$, and let $\mathcal{L}_{\mathrm{FM}}(v)$ denote Eq.~\ref{eq:fm} evaluated at $v$. The DiffusionNFT objective on batch $\mathcal{B}$ is
\begin{equation}
 \mathcal{L}_{\mathrm{NFT}} = \frac{1}{|\mathcal{B}|}\sum_{(x_1, r, \rho) \in \mathcal{B}} \Bigl[\rho\,\mathcal{L}_{\mathrm{FM}}(v_\theta) + (1-\rho)\,\mathcal{L}_{\mathrm{FM}}(2 v_{\mathrm{old}} - v_\theta)\Bigr],
 \qquad
 \mathcal{L} = \mathcal{L}_{\mathrm{NFT}} + \beta_{\mathrm{ret}}\,\mathcal{L}_{\mathrm{ret}},
 \label{eq:posttrain-loss}
\end{equation}
where the first term pulls the velocity towards positives and the reflected term $2 v_{\mathrm{old}} - v_\theta$ pushes it away from negatives relative to $\theta_{\mathrm{old}}$. The retention regulariser $\mathcal{L}_{\mathrm{ret}} = \sum_{c \in \{H, F, y\}} \lambda_c\, \mathrm{mean}\bigl(m_c \odot (v_{\theta, c} - v_{\theta_0, c})^2\bigr)$ anchors $v_\theta$ to the pretrained velocity $v_{\theta_0}$ of checkpoint $\theta_0$ on a separate replay batch $\mathcal{B}_{\mathrm{anc}}$ of MP-20 training crystals using the same channel weights $\lambda_c$ and masks $m_c$ as Eq.~\ref{eq:fm}.

\begin{figure}[!t]
\noindent\begin{minipage}{\linewidth}
\begin{algorithm}[H]
\caption{Online Joint DiffusionNFT Post-Training}
\label{alg:posttrain}
\small
\begin{algorithmic}[1]
\REQUIRE Pretrained EMA weights $\theta_0$; rounds $R$; steps per round $U$
\STATE $\theta \leftarrow \theta_0$; \quad $\mathcal{A} \leftarrow$ MP-20 training structures; \quad $H \leftarrow 0$
\FOR{$k = 1, \dots, R$}
  \STATE $\theta_{\mathrm{old}} \leftarrow \theta$
  \STATE $(\{\mathcal{P}_g\}, \mathcal{P}_\varnothing, \mathcal{N}_\varnothing) \leftarrow$ Algorithm~\ref{alg:posttrain-select}$(\theta_{\mathrm{old}}, \mathcal{A}, H)$
  \STATE Compute $\bar p$, $\rho_{\pm}$, $L_g$, and $\pi_i$ within each pool (Eq.~\ref{eq:family-reweight})
  \FOR{$u = 1, \dots, U$}
    \STATE $\mathcal{B} \leftarrow m_g$ pairs from each $\mathcal{P}_g$, drawn $\propto \pi_i$ and used at most $L_g$ times per round
    \STATE $\mathcal{B} \leftarrow \mathcal{B} \,\cup$ 24 unconditional rows: about $24\bar p$ positives from $\mathcal{P}_\varnothing$ ($\propto \pi_i$), the rest negatives from $\mathcal{N}_\varnothing$
    \STATE Build $x_t$ and $v^{*}$ for every row as in Algorithm~\ref{alg:pretrain}
    \STATE Take an AdamW step on $\mathcal{L}_{\mathrm{NFT}}(\mathcal{B}) + \beta_{\mathrm{ret}}\,\mathcal{L}_{\mathrm{ret}}(\mathcal{B}_{\mathrm{anc}})$ (Eq.~\ref{eq:posttrain-loss})
  \ENDFOR
\ENDFOR
\STATE \textbf{return} $\theta$
\end{algorithmic}
\end{algorithm}

\begin{algorithm}[H]
\caption{Positives and Negatives of One Round}
\label{alg:posttrain-select}
\small
\begin{algorithmic}[1]
\REQUIRE Rollout policy $\theta_{\mathrm{old}}$; archive $\mathcal{A}$; accepted-positive counts $H$
\STATE $\mathcal{P}_g \leftarrow \emptyset$ for all $g \in \mathcal{G}$
\REPEAT
  \FOR{each $g \in \mathcal{G}$ that still lacks positives}
    \STATE Draw 96 requests of $g$ and 8 candidates per request from $p_{\theta_{\mathrm{old}}}(\cdot \mid r)$; relax and score
    \IF{$g$ is a property group}
      \STATE Compute $u_g$ and $\tilde u_g$ (Eqs.~\ref{eq:posttrain-utility}--\ref{eq:pair-decay})
      \STATE Accept same-request pairs by decreasing $\tilde u_g^{+} - u_g^{-}$, with $a_g^{+} \ge a_g^{-}$, $\tilde u_g^{+} - u_g^{-} \ge \Delta_g$ and at most $C_g$ winners per $(\sigma, f)$
    \ELSE
      \STATE Per request: $\tilde x^{+} \leftarrow$ stable satisfying candidate with the lowest $E_{\mathrm{hull}}$; $\tilde x^{-} \leftarrow$ violating candidate closest in $E_{\mathrm{hull}}$
    \ENDIF
  \ENDFOR
  \FOR{each accepted pair whose $\tilde x^{+}$ passes the quality gate}
    \STATE Add the pair to $\mathcal{P}_g$, add $\tilde x^{+}$ to $\mathcal{A}$, and update $H$
  \ENDFOR
\UNTIL{every $\mathcal{P}_g$ holds enough positives}
\STATE Draw 1,024 unconditional samples from $p_{\theta_{\mathrm{old}}}(\cdot \mid \varnothing)$; relax and score
\STATE $\mathcal{P}_\varnothing \leftarrow$ unconditional positives passing the quality gate; \quad $\mathcal{N}_\varnothing \leftarrow$ unconditional negatives
\STATE \textbf{return} $\{\mathcal{P}_g\}$, $\mathcal{P}_\varnothing$, $\mathcal{N}_\varnothing$
\end{algorithmic}
\end{algorithm}
\end{minipage}
\end{figure}\par

\subsection{Inference}
\label{app:inference}

Table~\ref{tab:infer-hparams} summarises the inference configurations and sampling throughput.

\begin{table}[H]
\centering
\caption{\textbf{Inference configurations and runtime cost.}}
\label{tab:infer-hparams}
\footnotesize
\setlength{\tabcolsep}{12pt}
\renewcommand{\arraystretch}{0.96}
\begin{tabular}{ll}
\toprule
Parameter & Value\\
\midrule
Integration steps $K$ & 150\\
Default solver & Euler\\
Default anti-annealing schedule & $(a, s)=(4, 1)$\\
Default CFG scale & $w=1$\\
Formula anchoring & on (when full formula given)\\
Lattice anchoring & on for the main space-group benchmark\\
\midrule
Main sampling schedule (DNG) & $(a, s) = (96, 6)$\\
CSP solver & Heun\\
Default anti-annealing schedule (CSP) & $(a, s)=(12, 1)$\\
\midrule
Throughput ($w=1$) & $21\text{ s}$ per 1k crystals\\
Peak VRAM & $1.3\text{ GB}$\\
\bottomrule
\end{tabular}
\end{table}

\textbf{Classifier-free guidance (CFG).}
For conditional tasks, we combine the conditional velocity $\hat v_c$ and unconditional velocity $\hat v_\varnothing$ predicted by the same network via classifier-free guidance \citep{ho2022cfg},
\begin{equation}
 \hat v = \hat v_{\varnothing} + w\,(\hat v_c - \hat v_{\varnothing}),
\end{equation}
where $w=1$ corresponds to standard conditional sampling, $w>1$ amplifies conditioning strength, and $w=0$ recovers unconditional generation.

\textbf{Shifted time grid and anti-annealing.}
We integrate the velocity field over $K$ steps along a shifted time grid $t(u)=\tfrac{su}{1+(s-1)u}$ mapped from uniform $u\in[0,1]$, and apply late-stage anti-annealing to fractional coordinates to improve structural fidelity \citep{fieldforgeprior},
\begin{equation}
 F_{t+\Delta t} = \mathrm{wrap}\bigl(F_t + (1 + a\,t)\,\Delta t\,\hat v_F\bigr),
\end{equation}
with task-specific $(a,s)$ values listed in Table~\ref{tab:infer-hparams}.

\textbf{Discrete constraint enforcement.}
When elemental, exclusion, or count constraints are active, the rectified species read-out (Eqs.~\ref{eq:mask}--\ref{eq:velocity}) masks forbidden species in $B$ before converting the renormalised distribution $\tilde p_i(e)$ into $\hat v_{H,i}$, constraining continuous species trajectories to the convex hull of permitted elemental codes while bypassing the module when no discrete chemical constraint is present.

\textbf{Composition anchoring.}
From the implied clean species state $\hat H_1 = H_t + (1 - t)\hat v_H$, composition anchoring projects $\hat H_1$ onto the nearest padded target permutation in $\mathcal{C}(r)$ via Hungarian assignment (with CFG restricted to $F, y$):
\begin{equation}
\begin{aligned}
 (C^*, \pi^*) &\in \operatorname*{arg\,min}_{C \in \mathcal{C}(r),\; \pi \in S_N}
   \sum_{i=1}^{N} \bigl\|\hat H_{1,i} - C_{\pi(i)}\bigr\|_2^2, \\[3pt]
 \hat v'_{H,i} &= \frac{C^*_{\pi^*(i)} - H_{t,i}}{1 - t}.
\end{aligned}
\end{equation}

\textbf{Lattice anchoring (Bravais-lattice projection).}
For space-group requests, lattice anchoring symmetrises the lattice metric tensor $G$ of the implied clean cell $\hat y_1 = y_t + (1 - t)\hat v_y$ onto the target crystal family over centring-compatible transforms, writes the nearest candidate back as $\Pi(\hat y_1)$, and replaces the lattice velocity with
\begin{equation}
 \hat v'_y \;=\; \frac{\Pi(\hat y_1) - y_t}{1 - t},
\end{equation}
followed by one final projection after step $K$ (Table~\ref{tab:lattice-lock}).

\begin{table}[H]
\centering
\caption{\textbf{Training-free Bravais-lattice projection (lattice anchoring) on the 2,000-attempt space-group panel} (\%, $(a,s)=(4,1)$, tolerances $0.1$~\AA{} and $5^\circ$, protocol in Appendix~\ref{sec:details}). Space-group hit rate of the generated structures before (Pre-relax) and after (Relaxed) the 200-step NequIP relaxation.}
\label{tab:lattice-lock}
\small
\renewcommand{\arraystretch}{1.12}
\begin{tabular*}{0.92\linewidth}{@{\extracolsep{\fill}}lcrrrr@{}}
\toprule
Model & CFG & \multicolumn{2}{c}{Free Lattice Hit Rate} & \multicolumn{2}{c}{Anchored Lattice Hit Rate}\\
\cmidrule(lr){3-4}\cmidrule(l){5-6}
 & & Pre-relax & Relaxed & Pre-relax & Relaxed\\
\midrule
Pretrained & 1 & 8.75 & 29.95 & 30.55 & 30.90\\
Pretrained & 3 & 6.10 & 41.75 & 30.65 & 43.10\\
\midrule
\ff{} & 1 & 8.35 & 42.20 & 32.95 & 43.65\\
\ff{} & 3 & 2.50 & 56.45 & 21.65 & 55.05\\
\bottomrule
\end{tabular*}
\end{table}

\begin{algorithm}[H]
\caption{Sampling with CFG, Anti-Annealing, and Endpoint Projections}
\footnotesize
\begin{algorithmic}[1]
\REQUIRE Model $\theta$, request $r$, steps $K$, guidance $w$, schedule $(a, s)$
\STATE \textbf{if} $r$ is text \textbf{then} $r \leftarrow \mathrm{LLMParse}(r)$
\STATE Draw $H_0, y_0 \sim \mathcal{N}(0,I)$, \quad $F_0 \sim \mathcal{U}[0,1)^{N\times 3}$, \quad $t_j \leftarrow \frac{s(j/K)}{1+(s-1)(j/K)}$
\FOR{$j = 0, \dots, K-1$}
  \STATE $\Delta t_j \leftarrow t_{j+1} - t_j$
  \STATE $(\hat v_c, \cdot) \leftarrow \mathrm{Forward}_\theta(x_{t_j}, t_j, r)$, \quad $(\hat v_\varnothing, \cdot) \leftarrow \mathrm{Forward}_\theta(x_{t_j}, t_j, \varnothing)$
  \STATE $\hat v \leftarrow \hat v_\varnothing + w\,(\hat v_c - \hat v_\varnothing)$
  \IF{formula anchoring active}
    \STATE $\hat H_1 \leftarrow H_{t_j} + (1 - t_j)\hat v_{H,c}$, \quad $(C^*, \pi^*) \leftarrow \arg\min_{C \in \mathcal{C}(r),\,\pi \in S_N} \sum_{i=1}^{N}\|\hat H_{1,i} - C_{\pi(i)}\|_2^2$
    \STATE $\hat v_{H,i} \leftarrow \bigl(C^*_{\pi^*(i)} - H_{t_j,i}\bigr)/(1 - t_j)$
  \ENDIF
  \IF{lattice anchoring active}
    \STATE $\hat y_1 \leftarrow y_{t_j} + (1 - t_j)\hat v_y$, \quad $\hat v_y \leftarrow \bigl(\Pi(\hat y_1) - y_{t_j}\bigr)/(1 - t_j)$
  \ENDIF
  \STATE $H_{t_{j+1}} \leftarrow H_{t_j} + \Delta t_j \hat v_H$, \quad $y_{t_{j+1}} \leftarrow y_{t_j} + \Delta t_j \hat v_y$, \quad $F_{t_{j+1}} \leftarrow \mathrm{wrap}\bigl(F_{t_j} + (1 + a\,t_j)\Delta t_j \hat v_F\bigr)$
\ENDFOR
\STATE \textbf{if} lattice anchoring active \textbf{then} $y_{t_K} \leftarrow \Pi(y_{t_K})$
\STATE $e_i \leftarrow \arg\max_{e \in \mathcal{E} \cup \{\varnothing\}} \cos(H_{t_K,i}, c_e)$, \quad $\mathcal{I} \leftarrow \{i \mid e_i \neq \varnothing\}$
\STATE \textbf{return} Crystal $\bigl(\{e_i\}_{i \in \mathcal{I}},\, \{F_{t_K,i}\}_{i \in \mathcal{I}},\, \mathrm{DecodeLattice}(y_{t_K})\bigr)$
\end{algorithmic}
\end{algorithm}

\clearpage

\section{\corpus{} Dataset and Benchmarks}
\label{app:benchmarks}\label{sec:corpus}\label{sec:details}

\subsection{\corpus{} Dataset}

\corpus{} covers all 45,229 MP-20 crystals across 28 condition types (Table~\ref{tab:caption-coverage}). Each crystal pairs single- ($k=1$) and multi-attribute ($k=2$--$7$) natural-language requests checked by a deterministic validator. We construct composition, symmetry, and density conditions from the MP-20
crystal structures and use Materials Project data for band gaps, formation
energies, and magnetic, elastic, and dielectric properties
\cite{horton2025materialsproject}, supplementing these with $p$- and $n$-type
electrical and electronic thermal conductivities from the Ricci transport
database \cite{ricci2017transport} and lattice thermal conductivities from
Phonix \cite{ohnishi2026phonix}.

\begin{table}[H]
\centering
\caption{\textbf{\corpus{} splits, training coverage, and numerical formats for all 28 condition types.} Splits follow the official CDVAE MP-20 split, and all requests for one crystal stay in the same split. Transport attributes use two-sided intervals $[L, U]$ with ratio $R = U/L$.}
\label{tab:caption-coverage}
\footnotesize
\setlength{\tabcolsep}{4.5pt}
\renewcommand{\arraystretch}{0.96}
\begin{tabular*}{\textwidth}{@{\extracolsep{\fill}}lrrrr@{}}
\toprule
\multicolumn{5}{l}{\emph{A.\ Released requests by official CDVAE MP-20 material split}}\\
Split & Materials & Single attribute & Multiple attributes & Total requests\\
\midrule
Train & 27,136 & 501,637 & 881,603 & 1,383,240\\
Validation & 9,047 & 167,204 & 293,828 & 461,032\\
Test (released) & 9,046 & 167,400 & 293,949 & 461,349\\
\bottomrule
\end{tabular*}

\vspace{7pt}
\begin{tabular*}{\textwidth}{@{\extracolsep{\fill}}lrrrll@{}}
\toprule
\multicolumn{6}{l}{\emph{B.\ Training coverage and format specifications across all 28 condition types}}\\
Attribute & Materials & Share (\%) & Train requests & Unit & Format / interval widths\\
\midrule
Exact element set & 27,136 & 100.0 & 82,555 & -- & Exact species set\\
Required elements & 27,136 & 100.0 & 145,712 & -- & Required subset\\
Allowed elements & 27,136 & 100.0 & 83,690 & -- & Permitted superset\\
Excluded elements & 27,136 & 100.0 & 147,594 & -- & 1--5 forbidden species\\
Reduced formula & 27,136 & 100.0 & 84,036 & -- & Reduced stoichiometry\\
Primitive-cell formula & 27,136 & 100.0 & 83,741 & -- & Primitive-cell stoichiometry\\
Primitive-cell site count & 27,136 & 100.0 & 83,861 & sites & Integer ($1$--$20$)\\
Number of species & 27,136 & 100.0 & 83,572 & species & Integer ($1$--$8$)\\
Crystal system & 27,136 & 100.0 & 196,863 & -- & 7 crystal systems\\
Space group & 27,136 & 100.0 & 198,958 & -- & Intl.\ No.\ / H--M\\
Point group & 27,136 & 100.0 & 198,627 & -- & H--M / Schoenflies\\
\midrule
Mass density & 27,136 & 100.0 & 534,807 & g/cm$^3$ & 0.3, 0.5, 1.0, 2.0\\
Band gap & 27,136 & 100.0 & 281,773 & eV & 0.1, 0.3, 0.5, 1.0\\
Metallicity & 27,101 & 99.9 & 283,952 & -- & Binary (metal / non-metal)\\
Formation energy per atom & 27,136 & 100.0 & 533,899 & eV/atom & 0.1, 0.3, 0.5, 1.0\\
Magnetic ordering & 12,869 & 47.4 & 179,008 & -- & 4-class (FM, FiM, AFM, NM)\\
Volume magnetisation & 25,891 & 95.4 & 428,966 & $\mu_{\mathrm{B}}/\text{\AA}^3$ & 0.005, 0.01, 0.02, 0.05\\
Bulk modulus ($K_{\mathrm{VRH}}$) & 5,119 & 18.9 & 41,403 & GPa & 10--80\\
Shear modulus ($G_{\mathrm{VRH}}$) & 5,119 & 18.9 & 41,526 & GPa & 5--40\\
Young's modulus ($E_{\mathrm{iso}}$) & 5,119 & 18.9 & 41,487 & GPa & 10--100\\
Total dielectric constant & 2,940 & 10.8 & 17,013 & -- & 2--20\\
Electronic dielectric constant & 2,940 & 10.8 & 16,992 & -- & 0.5--5\\
Ionic dielectric constant & 2,940 & 10.8 & 17,135 & -- & 1--10\\
$p$-type electrical conductivity & 8,667 & 31.9 & 72,349 & S/m & Ratio $R\in\{1.5, 2, 3\}$\\
$n$-type electrical conductivity & 8,667 & 31.9 & 72,423 & S/m & Ratio $R\in\{1.5, 2, 3\}$\\
$p$-type electronic thermal cond. & 8,667 & 31.9 & 69,412 & W/(m$\cdot$K) & Ratio $R\in\{1.5, 2, 3\}$\\
$n$-type electronic thermal cond. & 8,667 & 31.9 & 69,263 & W/(m$\cdot$K) & Ratio $R\in\{1.5, 2, 3\}$\\
Lattice thermal conductivity $\kappa_L$ & 2,221 & 8.2 & 24,430 & W/(m$\cdot$K) & Ratio $R\in\{1.5, 2, 3\}$\\
\bottomrule
\end{tabular*}
\end{table}

\subsection{Point targets and native requests}
\label{app:request-protocols}

\paragraph{Comparisons with specialists.}
Figure~\ref{fig:radar}(1)--(2) and Table~\ref{tab:leaderboard} use the same point targets for every model within a task. Each request specifies one mass density, formation energy, magnetic moment per volume, space-group number, or band gap. A scalar input cannot distinguish an interval from its midpoint or an inequality from its boundary. We therefore exclude interval and one-sided requests from these comparisons. The first four tasks each use ten seeds with 200 test requests per seed (2,000 evaluation slots each). For band gap, Table~\ref{tab:leaderboard} evaluates a fixed 0~eV point target, drawing until we have 250 constructible candidates per seed across eight seeds (2,000 evaluation slots, applying the constructibility check before relaxation and without using predicted properties), together with 1,000 strictly positive band-gap point targets sampled without replacement from the official MP-20 test split. For space-group requests, \ff{} uses lattice anchoring.

Figure~\ref{fig:radar}(1)--(2) plots raw Conditional Hit Rate and Con-SUN percentages as grouped bar charts across six tasks (metallic 0~eV band gap, the 1,000-query positive band-gap panel, mass density, formation energy, space group, and magnetic moment density), comparing \ff{} and \ff{} (base) at $w=1$ against every MP-20-trained specialist supporting each task. Table~\ref{tab:leaderboard} selects the best specialist separately for each task and metric. Both formation-energy windows ($\pm0.10$ and $\pm0.45$~eV/atom) use the same structures, and Figure~\ref{fig:radar}(1)--(2) uses $\pm0.10$~eV/atom.

\paragraph{Comparisons within \ff{}.}
For space group, Figure~\ref{fig:radar}(3) and Table~\ref{tab:main} use the same 2,000 targets and lattice anchoring as Table~\ref{tab:leaderboard}. Architecture ablations use lattice anchoring on the first 500 native space-group requests. Post-training ablations and the joint versus single-task comparison use free lattices on all 2,000 native requests. Other internal tests use native primitive-cell requests from the \corpus{} test split. We preserve the requested relation, including the interval or inequality when specified. The band-gap targets remain fixed. We compare models on the same ordered requests within each task. Each task uses 2,000 attempts, except that the bulk, shear and Young's modulus evaluations use 1,000 each. Panel (3) divides each model's Con-SUN by the pretrained model's Con-SUN for that task.

\subsection{Property Evaluators, Calibration Accuracy, and Training--Evaluation Separation}
\label{app:evaluators}

\textbf{Shared relaxation and scoring.}
Every generated candidate, from both \ff{} and external specialists run with their authors' recommended samplers, undergoes 200 double-precision FIRE~\citep{bitzek2006fire} relaxation steps with NequIP-OAM-L~\citep{batzner2022nequip} before scoring. Once evaluation slots are fixed, unparseable outputs, invalid cells, relaxation failures, and predictor failures remain in the denominator as misses. Discrete element and count constraints must match exactly. For all space-group targets, including those in multi-property requests, we use spglib~\citep{togo2024spglib} on the relaxed cell with a distance tolerance of $0.1$~\AA{} and an angle tolerance of $5^\circ$. A hit requires an exact match to the requested international space-group number. For two-sided numerical intervals narrower than the point-target window at the midpoint, the point window is applied around the midpoint.

\textbf{Final unified evaluation suite.}
Table~\ref{tab:judges} serves as the single reference for all final property evaluators, calibration errors, and hit criteria across both request protocols.
\begin{itemize}
\item \emph{Mass density} is computed directly from the 200-step NequIP-OAM-L relaxed cell (0.8\% MARE on 496 cells from VASP; \citealp{kresse1996vasp}).
\item \emph{Convex-hull stability ($E_{\mathrm{hull}}$)} uses a \textbf{three-MLIP single-point ensemble} (ORB-v3, MACE, UMA; \citealp{rhodes2025orbv3,batatia2023foundation,wood2025uma,betala2026lemat}) evaluated directly on the NequIP-relaxed structure; a candidate counts as stable if it satisfies LeMat-Bulk~\citep{siron2025lematbulk} hull stability ($E_{\mathrm{hull}} \le 0.10$~eV/atom).
\item \emph{Formation energy ($E_\mathrm{f}$), band gap, metallicity, magnetic moment density, elastic moduli ($K_{\mathrm{VRH}}, G_{\mathrm{VRH}}, E_{\mathrm{iso}}$), refractive index, electronic transport, and lattice thermal conductivity ($\kappa_L$)} are evaluated with \textbf{FieldSense} (Tables~\ref{tab:judges} and~\ref{tab:pet-heads}), with formation energy scored in a primary window of $\pm 0.10$~eV/atom and a secondary window of $\pm 0.45$~eV/atom on the specialist panel, and elastic moduli evaluated via 5-fold $\log_{10} K_{\mathrm{VRH}}$ and $\log_{10} G_{\mathrm{VRH}}$ heads with $E_{\mathrm{iso}} = 9KG/(3K+G)$. On an independent audit of 3,738 generated crystals with VASP static band-gap ground truth, FieldSense cuts band-gap MAE on MLIP-relaxed inputs from 0.383~eV (fine-tuned ORB-v2; \citealp{neumann2024orb}) to \textbf{0.118~eV}, boosting 2~eV and 4~eV hit-selection $F_1$ from 0.526/0.676 to \textbf{0.821/0.889}.
\end{itemize}

\textbf{FieldSense.}
\fsname{} (hereafter FieldSense) is a 16-layer, 130M-parameter non-equivariant machine-learning interatomic potential, pretrained on OMat24~\citep{barrosoluque2024omat24} and then fine-tuned on MPtrj~\citep{deng2023chgnet} and sAlex~\citep{schmidt2024alexandria,barrosoluque2024omat24}. Every property in Table~\ref{tab:pet-heads} has its own fine-tuned copy. Each copy takes atom features from the backbone, averages them over the atoms, and maps the result to one number with a two-layer MLP (256 units). Band gap and shear modulus concatenate the outputs of the 8th and 16th layers with the final readout features (2,232 dimensions in total); the other heads use a learned weighted sum over all layers. The backbone and head are trained together with an L1 loss. The formation-energy head learns a correction to the formation energy computed from the potential's own energies. Band gap, refractive index, and shear and bulk moduli follow the official Matbench~\citep{dunn2020matbench} five-fold splits; formation energy uses fold 0 with three seeds. The magnetic-density head is trained on MPtrj, with the MP-20~\citep{xie2022cdvae} validation and test materials removed from the training set, and tested on the MP-20 test split, and the transport heads use the MP-20 training, validation and test splits; both use three seeds.

\textbf{Conversions and accuracy within the hit windows.}
The transport heads are trained on the database of \citet{ricci2017transport} and predict $\log_{10}(\sigma/\tau)$ and $\log_{10}(\kappa_e/\tau)$ at 300~K and a carrier concentration of $10^{18}$~cm$^{-3}$; we convert them to S/m and W/(m$\cdot$K) with $\tau = 10$~fs, the convention used for the dataset labels. The refractive-index head also scores the electronic dielectric constant through $\varepsilon_\infty = n^2$. Lattice thermal conductivity has no separate head: force constants come from FieldSense forces, and the Wigner transport equation~\citep{simoncelli2022wigner} is solved at 300~K ($\kappa_{\mathrm{SRME}} = 0.102$ on the 103 crystals of $\kappa$-103; \citealp{pota2024thermal}). On the test sets, the error is within the hit window for 97.7\% of band gaps ($\pm0.45$~eV), 99.3\% of formation energies ($\pm0.10$~eV/atom), 93.5\% of magnetic densities, 93.9\% of refractive indices ($\pm10\%$) and 85.4\% of $\kappa_L$ values ($\pm10\%$). For $\sigma$ and $\kappa_e$ it is within $\pm10\%$ for 24--29\% of crystals, and within an interval of ratio 3, 2 and 1.5 centred on the label for 69--74\%, 55--61\% and 40--46\%.

\begin{table}[H]
\centering
\caption{\textbf{Final property evaluators, calibration errors, and hit criteria.} Structures are scored after NequIP relaxation. $t$ is the target, $\hat y$ the prediction, and $\pm$ the standard deviation over folds or seeds. Magnetisation is in $\mu_{\mathrm{B}}/\text{\AA}^3$.}
\label{tab:judges}
\scriptsize
\setlength{\tabcolsep}{3.0pt}
\renewcommand{\arraystretch}{0.95}
\resizebox{\textwidth}{!}{\begin{tabular}{llll}
\toprule
Target property & Final evaluator & Calibration error & Hit criterion\\
\midrule
Mass density & NequIP-OAM-L relaxed cell & 0.8\% MARE (496 VASP) & $|\hat y-t|\le 0.05t$\\
Formation energy & Fine-tuned FieldSense & 5.06$\pm$0.02~meV/at.\ Matbench; 0.067~eV/at.\ VASP & $\pm0.10,\ \pm0.45$ eV/atom\\
Metallic (Bandgap 0 eV) & Fine-tuned FieldSense & 0.075$\pm$0.001~eV Matbench; 0.118~eV VASP & $\hat y\le 0.10$~eV\\
Bandgap  & Fine-tuned FieldSense & $F_1$ 0.821 / 0.889 (3,738 VASP) & $|\hat y-t|\le 0.45$~eV\\
Magn.\ density ($t\le 0.001$) & Fine-tuned FieldSense & 0.00297$\pm$0.00002 ($F_1$ 0.904, 8,716 MP-20) & $\hat y\le 0.002$\\
Magn.\ density ($t>0.001$) & Fine-tuned FieldSense & 0.00297$\pm$0.00002 ($F_1$ 0.904, 8,716 MP-20) & $|\hat y-t|\le\max(0.01,0.2t)$\\
Bulk modulus ($K_{\mathrm{VRH}}$) & FieldSense (5-fold) ($K$) & 0.0426$\pm$0.0016 ($\log_{10}$, Matbench) & $\pm10\%$\\
Shear modulus ($G_{\mathrm{VRH}}$) & FieldSense (5-fold) ($G$) & 0.0556$\pm$0.0004 ($\log_{10}$, Matbench) & $\pm10\%$\\
Young's modulus ($E_{\mathrm{iso}}$) & FieldSense ($K,G$) & -- & $\pm10\%$\\
Lattice thermal conductivity ($\kappa_L$) & FieldSense & $\kappa_{\mathrm{SRME}}$ 0.102 ($\kappa$-103, 103 crystals) & Point $\pm10\%$ or interval\\
$\sigma/\tau,\ \kappa_e/\tau$ ($p,n$) & Fine-tuned FieldSense & $\log_{10}$ MAE 0.23--0.26 (Table~\ref{tab:pet-heads}) & Point $\pm10\%$ or interval\\
Magnetic order & Prophet-Spin & -- & Class match\\
Refractive index ($n$) & Fine-tuned FieldSense & 0.218$\pm$0.077 MAE (Matbench) & Point $\pm10\%$ or interval\\
\midrule
Hull stability ($E_{\mathrm{hull}}$) & ORB-v3, MACE, UMA (single-pt.) & 0.05~eV/atom ($F_1$ 0.89--0.96) & $E_{\mathrm{hull}}\le 0.10$~eV/atom\\
\bottomrule
\end{tabular}}
\end{table}

\begin{table}[H]
\centering
\caption{\textbf{Validation accuracy of fine-tuned FieldSense property heads.} Entries are MAE unless stated, where lower is better; $F_1$ is higher-is-better. $\pm$ is the standard deviation over folds or seeds.}
\label{tab:pet-heads}
\footnotesize
\setlength{\tabcolsep}{5pt}
\renewcommand{\arraystretch}{0.95}
\begin{tabular*}{\textwidth}{@{\extracolsep{\fill}}llll@{}}
\toprule
Property (unit) & Benchmark & FieldSense & Strongest baseline\\
\midrule
Band gap (eV) & Matbench \texttt{mp\_gap} & \textbf{0.0754}$\pm$0.0008 & JMP-L 0.091; ORB-v2 0.093\\
Band gap screen ($F_1$, 1--3 eV) & GNoME 386k holdout & \textbf{0.920} & ORB-v2 0.884$^{a}$\\
Formation energy (meV/at.) & Matbench \texttt{mp\_e\_form} & \textbf{5.06}$\pm$0.02 & ORB-v2 9.4; JMP-L 10.1\\
Magn.\ density ($\mu_{\mathrm{B}}/\text{\AA}^3$) & MP-20 test & \textbf{0.00297}$\pm$0.00002 ($F_1$ 0.904) & ORB-v2 0.00345$^{b}$\\
Refractive index $n$ & Matbench \texttt{dielectric} & 0.218$\pm$0.077 & TriForces-MACE \textbf{0.159}\\
Shear modulus $\log_{10} G$ & Matbench \texttt{log\_gvrh} & \textbf{0.0556}$\pm$0.0004 & TriForces-eSEN 0.058\\
Bulk modulus $\log_{10} K$ & Matbench \texttt{log\_kvrh} & \textbf{0.0426}$\pm$0.0016 & TriForces-eSEN 0.043\\
Elec.\ cond.\ $\log_{10}(\sigma/\tau)$ ($p$ / $n$) & Ricci 300~K (MP-20) & \textbf{0.237 / 0.227} ($\pm$0.002 / 0.005) & TECSA-GNN 0.293 / 0.265$^{c}$\\
Elec.-therm.\ $\log_{10}(\kappa_e/\tau)$ ($p$ / $n$) & Ricci 300~K (MP-20) & \textbf{0.257 / 0.239} ($\pm$0.004 / 0.004) & TECSA-GNN 0.365 / 0.352$^{c}$\\
\bottomrule
\end{tabular*}
\par\vspace{3pt}\raggedright\footnotesize $^{a}$\,From MatterTune~\citep{kong2025mattertune} on about 381k GNoME~\citep{merchant2023gnome} structures. $^{b}$\,Fine-tuned by us with MatterTune on the same data and split. $^{c}$\,TECSA-GNN~\citep{zeng2026tecsa} reports results at 600~K and $10^{19}$~cm$^{-3}$ on its own dataset, where FieldSense reaches $\sigma$ 0.265/0.217 and $\kappa_e$ 0.344/0.280 for $p$/$n$ doping.\par JMP-L and TriForces entries are five-fold means, and ORB-v2 Matbench entries are fold-0 results from MatterTune. On fold 0, MatterTune also reports 0.053 for shear modulus with ORB-v2 and 0.033 for bulk modulus with JMP-S, against 0.055 and 0.041 for FieldSense averaged over three seeds. Baselines: JMP-L \citep{shoghi2024jmp}, ORB-v2 \citep{neumann2024orb}, TriForces \citep{ramlaoui2026triforces}, TECSA-GNN \citep{zeng2026tecsa}.\par
\end{table}

\textbf{Training-time RL screening vs.\ final evaluation evaluators.}
To prevent reward overfitting, joint DiffusionNFT screens every candidate exclusively with a training-only suite built on MP-20 training labels and the MP-20 training convex hull (Table~\ref{tab:judge-comparison}). Every stage (relaxation, hull and formation-energy scoring, and all property heads) is strictly disjoint between post-training and final evaluation.

\begin{table}[H]
\centering
\caption{\textbf{RL screening evaluators vs.\ final evaluators.} The two stages are strictly disjoint, and screening uses only MP-20 training labels and the training convex hull.}
\label{tab:judge-comparison}
\footnotesize
\setlength{\tabcolsep}{6pt}
\renewcommand{\arraystretch}{0.95}
\begin{tabular*}{\textwidth}{@{\extracolsep{\fill}}lll@{}}
\toprule
Stage / property & RL screening (train-only) & Final evaluation\\
\midrule
Relaxation (cond.\ \& unc.) & HyFF~\citep{wang2026hyff} \texttt{mat-flash} (200 FIRE) & NequIP-OAM-L (200 FIRE)\\
Hull stability ($E_{\mathrm{hull}}$) & HyFF \texttt{mat-pro} (MP-20 train hull) & ORB-v3, MACE, UMA (LeMat-Bulk)\\
Mass density & HyFF \texttt{mat-flash} relaxed cell & NequIP-OAM-L relaxed cell\\
Space group & spglib on \texttt{mat-flash} & spglib on NequIP, $0.1$~\AA{}, $5^\circ$\\
Formation energy & HyFF \texttt{mat-pro} (train ref.) & Fine-tuned FieldSense\\
Band gap & Fine-tuned JMP-L (MP-20 train) & Fine-tuned FieldSense\\
Magn.\ density & PRISM~\citep{sole2026prism} (MP-20 train) & Fine-tuned FieldSense\\
Bulk modulus ($K$) & \texttt{mat-flash} elastic tensor & FieldSense ($K$)\\
Shear \& Young's moduli ($G, E$) & \texttt{mat-flash} elastic tensor & FieldSense ($K,G$), $E=9KG/(3K+G)$\\
\bottomrule
\end{tabular*}
\end{table}

\subsection{De Novo Generation and Crystal Structure Prediction Protocols}
\label{app:dng-csp-protocol}

\textbf{De novo generation (DNG).}
Following LeMat-GenBench \citep{betala2026lemat} (Table~\ref{tab:dng-csp-spec}), each DNG run draws ten seeds $\times$ 250 constructible crystals, pre-relaxed with 200-step NequIP-OAM-L. Writing $UN$ for the unique-and-novel subset under pymatgen's \texttt{StructureMatcher}~\citep{ong2013pymatgen} against LeMat-Bulk, the disjoint stability rates are
\begin{equation}
\begin{aligned}
 S &= \bigl\{C : E_{\mathrm{hull}}(C) \le 0\bigr\},
 &\qquad
 MS &= \bigl\{C : 0 < E_{\mathrm{hull}}(C) \le 0.1\text{ eV/atom}\bigr\}, \\[2pt]
 \mathrm{SUN} &= \frac{|UN \cap S|}{N_{\mathrm{gen}}},
 &\qquad
 \mathrm{MSUN} &= \frac{|UN \cap MS|}{N_{\mathrm{gen}}},
\end{aligned}
\end{equation}
with three-MLIP hull energies (ORB-v3, MACE, UMA) scored as single points. 

\textbf{Crystal structure prediction (CSP).}
MR@$k$ ($k \in \{1, 20\}$) scores unrelaxed structures across all 9,046 MP-20 test compositions from independent seeds under pymatgen's \texttt{StructureMatcher} ($\mathrm{stol}=0.5$, $\mathrm{ltol}=0.3$, $\mathrm{angle\_tol}=10^\circ$; \citealp{xie2022cdvae,jiao2023diffcsp}), reporting match rate and matched-only dimensionless RMSE normalised by $(V/N)^{1/3}$.

\begin{table}[H]
\centering
\caption{\textbf{DNG and CSP evaluation specifications.} Protocols follow \citet{jiao2023diffcsp}, \citet{betala2026lemat}, and \citet{fieldforgeprior}.}
\label{tab:dng-csp-spec}
\footnotesize
\setlength{\tabcolsep}{4.5pt}
\renewcommand{\arraystretch}{0.90}
\begin{tabular*}{\textwidth}{@{\extracolsep{\fill}}ll@{\hspace{16pt}}ll@{}}
\toprule
\multicolumn{2}{l}{\emph{De Novo Generation (DNG)}} & \multicolumn{2}{l}{\emph{Crystal Structure Prediction (CSP)}}\\
\midrule
Benchmark suite & LeMat-GenBench & Test set & MP-20 test set\\
Seed count & 10 & Pre-relaxation & Unrelaxed\\
Generated Crystals & 250 per seed  & Matcher & \texttt{StructureMatcher}\\
MLIP for Pre-relaxation & NequIP-OAM-L & Tolerances & $\mathrm{stol}=0.5$, $\mathrm{ltol}=0.3$, $10^\circ$\\
Pre-relaxation steps & 200 & Test target & MR@1 and MR@20\\
MLIPs for $E_{\mathrm{hull}}$ & ORB-v3, MACE, UMA & Primary metrics & Match rate (\%), RMSE\\
Reference hull & LeMat-Bulk & RMSE metric & Matched structures only\\
Stability bands & $\le 0$ (SUN); $(0, 0.1]$ (MSUN) & RMSE normalisation & $(V/N)^{1/3}$\\
\bottomrule
\end{tabular*}
\end{table}

\clearpage

\section{Results and Ablation Studies}
\label{app:results}

\subsection{Capability Audit and Competitor Comparisons}
\label{app:cap-comp}

\textbf{Unified capability audit.}
Table~\ref{tab:capability} compares our model with 27 published conditional crystal generators in their coverage of chemistry, symmetry, and physical property control, organised by code availability and text interface. Our model supports chemistry, symmetry, and nine verified physical-property targets together within a single set of shared weights.

\begin{table}[H]
\centering
\caption{\textbf{Capability audit of released and unreleased conditional crystal generators.} Models are grouped by release status and text interface. \yes: supported by a shared model; \yes$^{\ast}$: supported with separate weights; \yes$^{\mathrm{c}}$: coarse only; $^{\dagger}$: directional edits only; \no: unsupported.}
\label{tab:capability}
\scriptsize
\setlength{\tabcolsep}{3.5pt}
\resizebox{\textwidth}{!}{\begin{tabular}{lcccccccccccc}
\toprule
 & Interface & \multicolumn{3}{c}{Chemistry \& symmetry} & \multicolumn{8}{c}{Physical properties}\\
\cmidrule(lr){2-2}\cmidrule(lr){3-5}\cmidrule(lr){6-13}
Generator & Free text & Element set & Full formula & Symmetry & Band gap & Density & Form.\ energy & Magnetism & Elasticity & Dielectric & Elec.\ cond. & Therm.\ cond.\\
\midrule
\multicolumn{13}{l}{\emph{I.\ Released generators: no text interface}}\\
CrystaLLM \citep{antunes2024crystallm} & \no & \no & \yes & \yes & \no & \no & \no & \no & \no & \no & \no & \no\\
Con-CDVAE \citep{ye2024concdvae} & \no & \no & \no & \no & \yessep & \no & \yessep & \no & \no & \no & \no & \no\\
CrystalFormer \citep{cao2024crystalformer,cao2025crystalformercsp} & \no & \yes & \yessep & \yes & \no & \no & \no & \no & \no & \no & \no & \no\\
MatterGen \citep{zeni2025mattergen} & \no & \yessep & \no & \yessep & \yessep & \no & \no & \yessep & \yessep & \no & \no & \no\\
UniGenX \citep{zhang2025unigenx} & \no & \no & \yessep & \no & \no & \yessep & \no & \yessep & \yessep & \no & \no & \no\\
WyFormer \citep{kazeev2025wyformer} & \no & \yessep & \no & \yes & \no & \no & \no & \no & \no & \no & \no & \no\\
CrysVCD \citep{cheng2025crysvcd} & \no & \no & \yes & \no & \no & \no & \no & \no & \no & \no & \no & \yessep\\
CrystalFlow \citep{luo2025crystalflow} & \no & \no & \yessep & \no & \no & \no & \yessep & \no & \no & \no & \no & \no\\
MatInvent \citep{chen2025matinvent} & \no & \no & \no & \no & \yessep & \yessep & \yescoarse & \yessep & \yessep & \yessep & \no & \no\\
CrystaLLM-$\pi$ \citep{bone2025crystallmpi} & \no & \no & \yes & \yes & \yessep & \yessep & \no & \no & \no & \no & \no & \no\\
ChargeDIFF \citep{park2026chargediff} & \no & \yessep & \no & \no & \yessep & \yessep & \no & \yessep & \no & \no & \no & \no\\
MatterGen-e \citep{okuda2026mattergene} & \no & \no & \no & \no & \yes & \no & \yes & \no & \no & \no & \no & \no\\
\midrule
\multicolumn{13}{l}{\emph{II.\ Released generators: text interface}}\\
NatureLM \citep{xia2025naturelm} & \yes & \yes & \no & \no & \no & \no & \no & \no & \yes & \no & \no & \no\\
Chemeleon \citep{park2025chemeleon} & \yes & \no & \yes & \yes & \no & \no & \no & \no & \no & \no & \no & \no\\
CrysText \citep{mohanty2026crystext} & \yes & \no & \yes & \yes & \no & \no & \no & \no & \no & \no & \no & \no\\
PLaID++ \citep{xu2026plaid} & \yes & \no & \yes & \yes & \yes & \no & \no & \no & \no & \no & \no & \no\\
CrystalReasoner \citep{wu2026crystalreasoner} & \yes & \no & \yes & \yes & \yes & \no & \yes & \no & \yes & \no & \no & \no\\
ALM \citep{edamadaka2026alm}$^{\dagger}$ & \yes & \yes & \yes & \yes & \no & \yes & \yes & \no & \no & \no & \no & \no\\
\midrule
\multicolumn{13}{l}{\emph{III.\ Unreleased generators: no text interface (paper-reported)}}\\
FTCP \citep{ren2020ftcp} & \no & \no & \no & \no & \yes & \no & \yes & \no & \no & \no & \no & \no\\
Mat2Seq \citep{yan2025mat2seq} & \no & \no & \yes & \no & \yessep & \no & \no & \no & \no & \no & \no & \no\\
Materium \citep{dobberstein2025materium} & \no & \no & \yes & \yes & \yes & \yes & \no & \yes & \no & \no & \no & \no\\
Creator \citep{kairos2026creator} & \no & \no & \yessep & \no & \yessep & \no & \no & \no & \no & \no & \no & \no\\
Chemeleon2 \citep{park2025chemeleon2} & \no & \no & \no & \no & \yessep & \no & \no & \no & \no & \no & \no & \no\\
\midrule
\multicolumn{13}{l}{\emph{IV.\ Unreleased generators: text interface (paper-reported)}}\\
Crystal-text LLM \citep{gruver2024crystaltextllm} & \yes & \no & \yes & \yes & \no & \no & \yescoarse & \no & \no & \no & \no & \no\\
TGDMat \citep{das2025tgdmat} & \yes & \no & \yes & \yes & \yescoarse & \no & \yescoarse & \no & \no & \no & \no & \no\\
CrystalICL \citep{wang2025crystalicl} & \yes & \no & \yes & \yes & \yes & \no & \yescoarse & \no & \no & \no & \no & \no\\
MatMind \citep{yao2026matmind} & \yes & \no & \no & \no & \yes & \no & \no & \yessep & \yes & \no & \no & \no\\
\midrule\midrule
\textbf{\ff{} (Ours)} & \yes & \yes & \yes & \yes & \yes & \yes & \yes & \yes & \yes & \yes & \yes & \yes\\
\bottomrule
\end{tabular}}
\end{table}

\clearpage
\textbf{Full \corpus{} test suite.}
Table~\ref{tab:main} reports full-attempt hit rates and Con-SUN across \corpus{} condition types under the evaluation suite in Table~\ref{tab:judges} for \ff{} (base) and \ff{}, together with matched random MP-20 screening baselines. Under free generation, open-stoichiometry element constraints achieve 84.35--95.65\% adherence, while inference-time composition anchoring lifts reduced and primitive-cell formula recovery to 98.70\% and 96.40\%. Across continuous physical and symmetry targets, joint DiffusionNFT consistently lifts both hit rate and Con-SUN.

\begin{table}[H]
\centering
\caption{\textbf{Results on the \corpus{} test split.} Hit rate / Con-SUN (\%) of \ff{} (base) and \ff{} on each task. Random MP-20 reports only the hit rate. The two metallicity classes each use 1,000 matched requests. Space group uses lattice anchoring on the 2,000 targets in Table~\ref{tab:leaderboard}. Bold marks the best value for each metric.}
\label{tab:main}
\scriptsize
\setlength{\tabcolsep}{2.5pt}
\renewcommand{\arraystretch}{1.10}
\resizebox{\textwidth}{!}{\begin{tabular}{@{}lrrrrr@{}}
\toprule
Target & Random MP-20 & \multicolumn{2}{c}{\ff{} (base)} & \multicolumn{2}{c}{\textbf{\ff{}}}\\
\cmidrule(lr){2-2}\cmidrule(lr){3-4}\cmidrule(l){5-6}
\emph{A. Individual tasks} & Hit (\%) & $w=1$ & $w=3$ & $w=1$ & $w=3$\\
\midrule
Exact element set & 0.00 & \textbf{85.45} / 20.15 & 77.05 / 19.60 & 76.35 / \textbf{23.40} & 60.95 / 19.20\\
Allowed elements & 0.40 & \textbf{85.55} / 23.10 & 81.05 / \textbf{24.05} & 77.65 / 23.70 & 66.10 / 21.65\\
Required elements & 4.40 & 84.35 / 23.00 & \textbf{91.95} / 26.60 & 87.80 / \textbf{29.30} & 85.25 / 20.65\\
Excluded elements & 92.65 & \textbf{95.65} / 29.65 & 95.30 / 28.65 & 93.30 / \textbf{38.75} & 93.45 / 26.90\\
Reduced formula & 0.00 & \textbf{62.25} / 8.80 & 57.40 / \textbf{9.80} & 59.55 / 9.00 & 49.10 / 8.60\\
Primitive-cell formula & 0.00 & \textbf{67.25} / \textbf{10.65} & 62.40 / 10.20 & 64.40 / 9.20 & 54.35 / 8.80\\
Primitive-cell sites & 8.00 & 76.45 / 21.55 & 91.80 / 24.95 & 81.65 / 26.70 & \textbf{93.10} / \textbf{31.70}\\
Number of species & 42.45 & 62.20 / 14.75 & \textbf{68.70} / 8.15 & 56.00 / \textbf{15.05} & 64.80 / 7.30\\
\midrule
Crystal system & 14.95 & 42.70 / 11.20 & 51.85 / 11.65 & 49.30 / \textbf{16.05} & \textbf{63.15} / 13.20\\
Point group & 10.50 & 32.10 / 5.95 & 43.85 / 6.55 & 38.55 / 7.85 & \textbf{56.65} / \textbf{8.70}\\
Space group (anchored) & 4.03 & 30.90 / 4.10 & 43.10 / 7.65 & 43.65 / 8.05 & \textbf{55.05} / \textbf{9.00}\\
\midrule
Density (g/cm$^3$) & 12.00 & 46.10 / 16.10 & 60.90 / 22.85 & 56.80 / 33.25 & \textbf{70.70} / \textbf{38.85}\\
Formation energy (eV/at.) & 13.75 & 42.25 / 16.35 & 54.65 / 20.45 & 52.20 / 30.20 & \textbf{60.65} / \textbf{36.00}\\
Metallicity (1,000) & 62.10 & 90.60 / 28.70 & 98.60 / 31.60 & 99.50 / 54.40 & \textbf{100.00} / \textbf{54.80}\\
Non-metallicity (1,000) & 38.80 & 58.60 / 23.90 & \textbf{73.20} / \textbf{31.40} & 54.90 / 29.00 & 62.20 / 30.90\\
Metallic (Bandgap 0 eV) & 61.65 & 90.05 / 29.50 & 98.45 / 31.45 & 99.45 / \textbf{54.90} & \textbf{99.85} / 52.35\\
Band gap 2 eV (eV) & 9.30 & 22.45 / 8.55 & 28.45 / 11.65 & 34.05 / 14.30 & \textbf{48.30} / \textbf{17.35}\\
Band gap 4 eV (eV) & 3.75 & 34.65 / 10.20 & 41.85 / 14.15 & 46.35 / 15.60 & \textbf{54.70} / \textbf{20.90}\\
Bandgap (positive) (1,000) & 17.10 & 33.70 / 11.60 & 44.60 / 17.80 & 47.50 / 26.10 & \textbf{52.30} / \textbf{26.40}\\
Vol.\ magnetisation ($\mu_{\mathrm{B}}/\text{\AA}^3$) & 52.70 & 66.35 / 22.40 & 78.70 / 26.40 & 75.95 / \textbf{37.35} & \textbf{86.25} / 34.50\\
Bulk modulus (GPa) & 12.70 & 35.50 / 7.60 & 45.50 / 3.70 & 45.90 / \textbf{18.30} & \textbf{49.40} / 15.20\\
Shear modulus (GPa) & 12.10 & 28.50 / 5.90 & 37.20 / 2.60 & 37.00 / \textbf{14.70} & \textbf{40.00} / 8.60\\
Young's modulus (GPa) & 13.10 & 29.50 / 5.50 & 38.60 / 3.50 & 33.50 / \textbf{12.00} & \textbf{39.50} / 6.00\\
\midrule
\multicolumn{6}{@{}l}{\emph{B. Formula anchoring}}\\
Reduced formula & 0.00 & \textbf{98.70} / 22.15 & 98.65 / 21.65 & 98.45 / \textbf{23.60} & 98.15 / 23.20\\
Primitive-cell formula & 0.00 & 96.40 / 22.05 & \textbf{96.65} / \textbf{22.35} & 96.50 / 22.10 & 96.15 / 21.95\\
\bottomrule
\end{tabular}}
\end{table}

\textbf{MP-20 specialist benchmarks (backing Figure~\ref{fig:radar}(1)--(2)).}
Table~\ref{tab:leaderboard} reports Hit rate / Con-SUN (\%) across the six MP-20 benchmarks in Figure~\ref{fig:radar}(1)--(2) under the evaluators in Table~\ref{tab:judges}. \ff{} (base) exceeds the best MP-20 specialist on four of the six Con-SUN tasks at $w=1$ and all six at $w=3$. After joint DiffusionNFT, a single \ff{} checkpoint at $w=1$ leads on all six Con-SUN benchmarks and five of six hit rates.

\begin{table}[H]
\centering
\caption{\textbf{Comparison with MP-20 specialists.} Hit rate / Con-SUN (\%). Random MP-20 is the hit rate of matched training-set screening. When different specialists give the best hit rate and the best Con-SUN, both are listed. Figure~\ref{fig:radar}(1)--(2) plots the $w=1$ columns with the $\pm0.10$~eV/atom formation-energy window. Bold marks the best value in each row. $^{\ddagger}$Targets are sampled without replacement from the official MP-20 test split, and a hit requires $|\hat y - t|\le 0.45$~eV.}
\label{tab:leaderboard}
\scriptsize
\setlength{\tabcolsep}{2.2pt}
\renewcommand{\arraystretch}{1.02}
\resizebox{\textwidth}{!}{\begin{tabular}{@{}llrrrrrr@{}}
\toprule
 & & Random MP-20 & & \multicolumn{2}{c}{\ff{} (base)} & \multicolumn{2}{c}{\textbf{\ff{}}}\\
\cmidrule(lr){3-3}\cmidrule(lr){5-6}\cmidrule(l){7-8}
Target & Specialist & Hit (\%) & Best & $w{=}1$ & $w{=}3$ & $w{=}1$ & $w{=}3$\\
\midrule
Metallic (Bandgap 0 eV) & MatterGen-e (Bader / ADOS) & 64.35 & 99.05 / 27.25 & 91.25 / 28.60 & 99.60 / 31.00 & 99.90 / \textbf{53.05} & \textbf{100.00} / 49.65\\
Bandgap (positive)$^{\ddagger}$ & ChargeDIFF / MatterGen-e (Bader) & 16.29 & 35.70 / 15.30 & 33.70 / 11.60 & 44.60 / 17.80 & 47.50 / 26.10 & \textbf{52.30} / \textbf{26.40}\\
Density & ChargeDIFF & 6.20 & 48.40 / 13.80 & 38.15 / 13.85 & 57.10 / 21.30 & 51.55 / 27.65 & \textbf{65.45} / \textbf{36.10}\\
Formation energy ($\pm 0.10$) & MatterGen-e (ADOS) & 8.10 & 37.70 / 13.70 & 38.20 / 13.80 & 49.25 / 17.90 & 45.95 / 27.10 & \textbf{56.85} / \textbf{31.95}\\
Formation energy ($\pm 0.45$) & MatterGen-e (Bader) & 32.56 & 91.20 / 27.15 & 87.60 / 31.00 & 95.70 / 32.75 & 93.30 / \textbf{51.40} & \textbf{97.10} / \textbf{51.40}\\
Space group & CrystalFormer & 4.03 & \textbf{63.90} / 7.05 & 30.90 / 4.10 & 43.10 / 7.65 & 43.65 / 8.05 & 55.05 / \textbf{9.00}\\
Magn.\ density & ChargeDIFF & 54.89 & 76.50 / 20.65 & 66.55 / 22.65 & 82.80 / 27.30 & 78.40 / \textbf{38.65} & \textbf{88.40} / 35.55\\
\bottomrule
\end{tabular}}
\end{table}

\FloatBarrier
\subsection{Multi-Property Composition Results}
\label{app:joint}

Table~\ref{tab:multi} uses matched official MP-20 test targets. The joint, single-property and empty requests share target materials. 

\begin{table}[H]
\centering
\caption{\textbf{Multi-property composition.} $J$ is the joint hit rate of \ff{} (base), $\Pi$ is the product of its single-property hit rates, and brackets give the 95\% interval of $J/\Pi$. Uncond.\ is the matched empty-request rate. SG denotes a lattice-anchored space-group request. For SG with a 4~eV gap, $J/\Pi\approx 0.999$ rounds to $1.00$.}
\label{tab:multi}
\footnotesize
\setlength{\tabcolsep}{4pt}
\renewcommand{\arraystretch}{0.94}
\begin{tabular*}{\textwidth}{@{\extracolsep{\fill}}llrrlr@{}}
\toprule
Targets & Requested & $J$ & $\Pi$ & $J/\Pi$ [95\% CI] & Uncond.\\
\midrule
All & SG + $\rho$ & 13.7 & 11.05 & 1.24 [1.02, 1.50] & 0.0\\
 & SG + $E_\mathrm{f}$ & 14.5 & 10.78 & 1.34 [1.11, 1.62] & 0.4\\
 & $\rho$ + $E_\mathrm{f}$ & 17.3 & 13.87 & 1.25 [1.05, 1.46] & 1.1\\
 & SG + $\rho$ + $E_\mathrm{f}$ & 7.5 & 4.06 & 1.85 [1.43, 2.33] & 0.0\\
\midrule
Metallic (Bandgap 0 eV) & SG + gap & 37.4 & 32.61 & 1.15 [1.02, 1.28] & 3.4\\
 & $\rho$ + gap & 39.3 & 38.11 & 1.03 [0.93, 1.15] & 5.7\\
 & $E_\mathrm{f}$ + gap & 40.1 & 35.54 & 1.13 [1.01, 1.25] & 8.7\\
 & All four & 10.0 & 5.26 & 1.90 [1.50, 2.37] & 0.0\\
\midrule
Gap 2 eV & SG + gap & 6.9 & 6.32 & 1.09 [0.81, 1.44] & 0.2\\
 & $\rho$ + gap & 8.5 & 8.13 & 1.05 [0.81, 1.35] & 0.4\\
 & $E_\mathrm{f}$ + gap & 6.2 & 6.63 & 0.94 [0.69, 1.22] & 0.1\\
 & All four & 1.3 & 0.62 & 2.11 [1.06, 3.55] & 0.0\\
\midrule
Gap 4 eV & SG + gap & 8.7 & 8.71 & 1.00 [0.77, 1.26] & 0.1\\
 & $\rho$ + gap & 10.1 & 9.95 & 1.01 [0.80, 1.27] & 0.3\\
 & $E_\mathrm{f}$ + gap & 13.1 & 9.70 & 1.35 [1.10, 1.65] & 0.1\\
 & All four & 1.3 & 0.83 & 1.57 [0.77, 2.56] & 0.0\\
\bottomrule
\end{tabular*}
\end{table}

\FloatBarrier
\subsection{From-Scratch Architecture and Pretraining Ablations}
\label{sec:ablation}

\textbf{Full multi-task architecture and loss ablations (backing Table~\ref{tab:ablation-arch}).}
Table~\ref{tab:ablation-arch-full} reports metallic and non-metallic requests separately. For space group, Table~\ref{tab:ablation-arch} uses 500 native requests. Here we use the 2,000 targets in Table~\ref{tab:leaderboard}. Replacing per-site element cross-attention with global AdaLN slots saves 21.1\% of parameters but lowers both reduced- and primitive-formula hit rates. Dropping per-site element cross-entropy sharply reduces allowed-element and excluded-element adherence, while removing the set-level composition loss drops primitive-cell formula hits from 68.6\% to 49.8\%.

\begin{table}[H]
\centering
\caption{\textbf{Full architecture and pretraining-loss ablations.} Hit rate / Con-SUN (\%) at $w=1$ and $(a,s)=(4,1)$. Each task uses 500 test requests, except positive band gaps (1,000) and space group (2,000). The 500 metallicity requests comprise 321 metallic and 179 non-metallic targets. Space group uses lattice anchoring as in Table~\ref{tab:leaderboard}. Bold marks the best value for each metric.}
\label{tab:ablation-arch-full}
\footnotesize
\setlength{\tabcolsep}{3.5pt}
\renewcommand{\arraystretch}{1.18}
\begin{tabular*}{\linewidth}{@{\extracolsep{\fill}}lrrrr@{}}
\toprule
Target & \ff{} (base) & CrossAttention $\to$ AdaLN & $-\,\mathcal{L}_{\mathrm{CE}}$ & $-\,\mathcal{L}_{\mathrm{set}}$\\
\midrule
Exact element set & 85.8 / \textbf{21.0} & \textbf{89.0} / 19.4 & 67.8 / 18.0 & 68.0 / 14.4\\
Allowed elements & 82.2 / \textbf{24.2} & \textbf{83.4} / 22.4 & 43.8 / 5.6 & 70.8 / 20.8\\
Required elements & 83.6 / 24.4 & \textbf{86.4} / \textbf{25.4} & 75.8 / 10.6 & 79.2 / 21.0\\
Excluded elements & 96.0 / 29.8 & 90.8 / 25.6 & 70.0 / 10.4 & \textbf{96.4} / \textbf{30.6}\\
Reduced formula & 65.0 / 8.8 & 53.6 / 7.4 & \textbf{69.0} / \textbf{10.0} & 45.2 / 5.4\\
Primitive-cell formula & \textbf{68.6} / 11.0 & 59.8 / 9.6 & 68.2 / \textbf{14.8} & 49.8 / 4.8\\
Primitive-cell sites & 76.0 / 21.2 & \textbf{78.4} / \textbf{22.2} & 29.2 / 10.0 & 69.0 / 18.4\\
Number of species & 61.4 / \textbf{15.6} & \textbf{61.6} / 15.0 & 32.8 / 1.2 & 53.4 / 11.4\\
Space group (anchored) & 30.90 / 4.10 & \textbf{31.20} / \textbf{5.25} & 25.80 / 4.10 & 28.90 / 4.70\\
Density & 45.8 / \textbf{17.4} & \textbf{50.2} / 17.2 & 43.8 / 17.0 & 44.8 / 14.0\\
Formation energy ($\pm 0.10$) & 42.0 / \textbf{16.8} & \textbf{43.6} / 15.4 & 37.4 / 14.8 & 42.2 / 16.6\\
Metallicity (321) & \textbf{91.0} / \textbf{36.1} & \textbf{91.0} / 31.8 & 87.5 / 33.3 & 90.3 / 30.5\\
Non-metallicity (179) & \textbf{55.9} / 19.0 & 54.7 / 18.4 & 53.6 / \textbf{19.6} & 54.2 / 18.4\\
Metallic (Bandgap 0 eV) & 89.6 / \textbf{34.6} & \textbf{90.4} / 31.0 & 87.4 / 33.0 & 90.2 / 31.2\\
Band gap 2 eV & 21.6 / 7.2 & 18.4 / 6.2 & 14.4 / 6.0 & \textbf{22.0} / \textbf{8.6}\\
Band gap 4 eV & \textbf{35.4} / 10.8 & 26.8 / 8.4 & 26.0 / 9.8 & 34.2 / \textbf{13.4}\\
Bandgap (positive) & \textbf{33.7} / 11.6 & 33.6 / \textbf{12.7} & 29.8 / 11.3 & 33.2 / 11.9\\
Vol.\ magnetisation & 65.4 / \textbf{22.0} & \textbf{65.8} / 20.8 & 60.2 / 21.8 & 65.6 / 21.6\\
\bottomrule
\end{tabular*}
\end{table}

\clearpage
\subsection{Post-Training Ablations}
\label{app:ablation-post}

\textbf{Full multi-task post-training component ablations .}
Table~\ref{tab:ablation-rl-full} compares four variants of fixed-quota joint DiffusionNFT from the same \ff{} (base) checkpoint. The single-round variant uses all 2,000 updates in one round. The other variants distribute them over ten rounds. For space group, we use lattice anchoring here and free lattices in Table~\ref{tab:ablation-rl}.

\begin{table}[H]
\centering
\caption{\textbf{Full post-training component ablations.} Hit rate / Con-SUN (\%) at $w=1$ and $(a,s)=(4,1)$. Each task uses 2,000 requests, except the two metallicity classes, positive band gaps and elastic moduli (1,000 each). Space group uses lattice anchoring on the targets in Table~\ref{tab:leaderboard}. Bold marks the best value for each metric.}
\label{tab:ablation-rl-full}
\scriptsize
\setlength{\tabcolsep}{2.4pt}
\renewcommand{\arraystretch}{0.88}
\resizebox{\textwidth}{!}{\begin{tabular}{lrrrrrr}
\toprule
Target & \ff{} (base) & \textbf{\ff{}} & Single round & Frozen backbone & $-$ Dedup & $-$ Gate\\
\midrule
Exact element set & 85.45 / 20.15 & 76.35 / 23.40 & 83.40 / 21.10 & 79.65 / 17.25 & 79.95 / \textbf{24.05} & \textbf{86.75} / 23.35\\
Allowed elements & 85.55 / 23.10 & 77.65 / 23.70 & 84.45 / 23.50 & 78.90 / 18.70 & 79.85 / 24.55 & \textbf{86.65} / \textbf{25.40}\\
Required elements & 84.35 / 23.00 & 87.80 / 29.30 & 86.25 / 25.65 & 87.65 / 16.85 & 88.50 / 28.05 & \textbf{93.90} / \textbf{30.35}\\
Excluded elements & \textbf{95.65} / 29.65 & 93.30 / \textbf{38.75} & 93.45 / 32.60 & 90.15 / 20.70 & 95.45 / 33.15 & 95.60 / 36.05\\
Reduced formula & 62.25 / 8.80 & 59.55 / \textbf{9.00} & 60.60 / 8.35 & \textbf{62.50} / 8.50 & 59.15 / 8.50 & 55.60 / 7.60\\
Primitive-cell formula & \textbf{67.25} / \textbf{10.65} & 64.40 / 9.20 & 67.05 / 9.80 & 64.25 / 9.05 & 64.00 / 9.00 & 61.60 / 9.30\\
Primitive-cell sites & 76.45 / 21.55 & 81.65 / \textbf{26.70} & 79.25 / 24.45 & 79.75 / 19.15 & \textbf{81.95} / 26.60 & 74.10 / 23.00\\
Number of species & 62.20 / 14.75 & 56.00 / 15.05 & 60.40 / 15.20 & \textbf{63.30} / 14.10 & 59.85 / \textbf{16.15} & 55.90 / 16.10\\
\midrule
Crystal system & 42.70 / 11.20 & 49.30 / \textbf{16.05} & 47.10 / 13.20 & \textbf{54.05} / 15.05 & 51.80 / 15.35 & 46.25 / 12.55\\
Point group & 32.10 / 5.95 & 38.55 / \textbf{7.85} & 35.35 / 6.10 & \textbf{42.80} / 6.85 & 40.80 / 7.75 & 38.20 / 6.30\\
Space group (anchored) & 30.90 / 4.10 & 43.65 / \textbf{8.05} & 37.95 / 5.60 & 44.05 / 7.45 & \textbf{46.65} / 7.00 & 44.50 / 6.05\\
\midrule
Density & 46.10 / 16.10 & \textbf{56.80} / \textbf{33.25} & 49.75 / 21.00 & 55.10 / 24.85 & 56.75 / 31.35 & 55.95 / 25.75\\
Formation energy ($\pm 0.10$) & 42.25 / 16.35 & \textbf{52.20} / \textbf{30.20} & 46.15 / 20.80 & 50.00 / 22.85 & 51.10 / 28.20 & 47.80 / 23.95\\
Metallicity (1,000) & 90.60 / 28.70 & \textbf{99.50} / \textbf{54.40} & 96.00 / 31.70 & 97.90 / 42.80 & \textbf{99.50} / 43.20 & 99.10 / 42.90\\
Non-metallicity (1,000) & 58.60 / 23.90 & 54.90 / 29.00 & 60.40 / 25.70 & \textbf{60.90} / 25.60 & 56.90 / \textbf{29.30} & 57.30 / 29.20\\
Metallic (Bandgap 0 eV) & 90.05 / 29.50 & 99.45 / \textbf{54.90} & 95.10 / 32.25 & 97.75 / 42.70 & \textbf{99.50} / 43.80 & 98.90 / 42.60\\
Band gap 2 eV & 22.45 / 8.55 & 34.05 / 14.30 & 31.60 / 11.55 & \textbf{36.95} / 11.65 & 33.00 / 14.30 & 28.90 / \textbf{15.55}\\
Band gap 4 eV & 34.65 / 10.20 & 46.35 / \textbf{15.60} & 38.65 / 11.35 & 49.30 / 12.10 & \textbf{58.80} / 12.05 & 43.80 / 11.00\\
Bandgap (positive) & 33.70 / 11.60 & 47.50 / \textbf{26.10} & 37.30 / 15.30 & 47.90 / 18.30 & \textbf{48.00} / 22.30 & 41.10 / 19.40\\
Vol.\ magnetisation & 66.35 / 22.40 & \textbf{75.95} / \textbf{37.35} & 71.60 / 25.25 & 73.40 / 29.40 & 74.40 / 33.40 & 74.65 / 31.65\\
Bulk modulus & 35.50 / 7.60 & \textbf{45.90} / \textbf{18.30} & 41.00 / 10.00 & 42.80 / 11.40 & 43.70 / 15.00 & 39.70 / 13.30\\
Shear modulus & 28.50 / 5.90 & \textbf{37.00} / \textbf{14.70} & 31.90 / 7.30 & 35.60 / 10.90 & 36.40 / 13.30 & 35.10 / 10.90\\
Young's modulus & 29.50 / 5.50 & 33.50 / 12.00 & 31.70 / 7.00 & 34.30 / 9.10 & \textbf{35.80} / \textbf{13.20} & 35.20 / 11.10\\
\bottomrule
\end{tabular}}
\end{table}

\textbf{Exposure-matched joint vs.\ single-task DiffusionNFT.}
Table~\ref{tab:joint-vs-single} compares joint \ff{} with exposure-matched single-task DiffusionNFT. With lattice anchoring, single-task training achieves a higher space-group hit rate (56.85\% vs.\ 43.65\%), while joint training achieves a higher Con-SUN (8.05\% vs.\ 6.50\%).

\begin{table}[H]
\centering
\caption{\textbf{Exposure-matched joint vs.\ single-task DiffusionNFT.} Hit rate / Con-SUN (\%) after ten rounds from \ff{} (base) at $w=1$ and $(a,s)=(4,1)$. Each task uses 2,000 requests, except the two metallicity classes, positive band gaps and elastic moduli (1,000 each). Space group uses lattice anchoring as in Table~\ref{tab:leaderboard}. Bold marks the better post-trained model per metric.}
\label{tab:joint-vs-single}
\scriptsize
\setlength{\tabcolsep}{2.5pt}
\renewcommand{\arraystretch}{0.92}
\begin{tabular*}{\textwidth}{@{\extracolsep{\fill}}lrrr@{}}
\toprule
Task & \ff{} (base) & Single-task NFT (exposure-matched) & \textbf{Joint NFT (\ff{})}\\
\midrule
Space group (anchored) & 30.90 / 4.10 & \textbf{56.85} / 6.50 & 43.65 / \textbf{8.05}\\
Density & 46.10 / 16.10 & \textbf{60.80} / 29.35 & 56.80 / \textbf{33.25}\\
Metallicity (1,000) & 90.60 / 28.70 & \textbf{99.60} / 24.90 & 99.50 / \textbf{54.40}\\
Non-metallicity (1,000) & 58.60 / 23.90 & \textbf{76.10} / \textbf{30.80} & 54.90 / 29.00\\
Formation energy & 42.25 / 16.35 & \textbf{54.70} / 28.30 & 52.20 / \textbf{30.20}\\
Magn.\ density & 66.35 / 22.40 & \textbf{78.50} / 30.45 & 75.95 / \textbf{37.35}\\
Bulk modulus & 35.50 / 7.60 & \textbf{48.40} / \textbf{18.90} & 45.90 / 18.30\\
Shear modulus & 28.50 / 5.90 & 33.50 / 11.00 & \textbf{37.00} / \textbf{14.70}\\
Young's modulus & 29.50 / 5.50 & 32.50 / 9.80 & \textbf{33.50} / \textbf{12.00}\\
Metallic (Bandgap 0 eV) & 90.05 / 29.50 & \textbf{99.80} / 53.10 & 99.45 / \textbf{54.90}\\
Band gap 2 eV & 22.45 / 8.55 & 31.30 / \textbf{14.90} & \textbf{34.05} / 14.30\\
Band gap 4 eV & 34.65 / 10.20 & \textbf{69.85} / 7.70 & 46.35 / \textbf{15.60}\\
Bandgap (positive) & 33.70 / 11.60 & 46.90 / \textbf{28.00} & \textbf{47.50} / 26.10\\
\bottomrule
\end{tabular*}
\end{table}

\clearpage

\clearpage

\section{Language Interface and Application Analysis}
\label{app:language}\label{app:needs}
\begingroup

\textbf{Application descriptions.}
Table~\ref{tab:application-captions} lists the five requests used in
Section~\ref{sec:ood}. Only the acoustic matching and epitaxial substrate
requests specify numerical targets. Since \ff{} cannot condition directly
on acoustic impedance or film strain, the LLM must express these targets
in terms of the available constraints.

\begin{table}[!htb]
\centering
\caption{\textbf{Original user messages for the five applications.} Each call used one message from the right column. Task names were omitted from the input.}
\label{tab:application-captions}
\small
\setlength{\tabcolsep}{4pt}
\renewcommand{\arraystretch}{1.04}
\begin{tabular}{@{}p{.19\linewidth}p{.79\linewidth}@{}}
\toprule
Task & User message\\
\midrule
Mirror substrate & I'm looking for a lightweight ceramic material for the mirror substrate of a space telescope. The mirror needs to maintain its precise optical shape while minimizing the mass of the optical assembly, so a high stiffness-to-weight ratio is particularly important.\\
\addlinespace[1.5pt]
Low compressibility & I'm looking for a crystalline metallic material for precision components exposed to high hydrostatic pressures. It should retain its dimensions as much as possible under compression and exhibit exceptionally low volumetric compressibility.\\
\addlinespace[1.5pt]
Acoustic matching & I'm looking for a crystalline material that could serve as the first acoustic matching layer in a multilayer ultrasonic transducer. It should provide an intermediate acoustic impedance of approximately 18--20 MRayl between the piezoelectric ceramic and the subsequent matching layers.\\
\addlinespace[1.5pt]
Epitaxial substrate & I'm looking for a single-crystal oxide substrate for the epitaxial growth of SrTiO3 thin films. The substrate should introduce approximately 1\% biaxial tensile strain in the film at room temperature while providing a nearly square in-plane lattice.\\
\addlinespace[1.5pt]
Auxetic crystal & I'm looking for a cubic single-crystal material for a mechanical element that expands laterally when stretched along a suitable crystallographic direction. The material should exhibit an intrinsic auxetic response without relying on engineered porous or lattice architectures.\\
\bottomrule
\end{tabular}
\end{table}

\begin{samepage}
\textbf{Language model inputs.}
Each call paired one request with the base prompt below. We supplied no
reference structures or additional thresholds. Only numerical bounds
and discrete controls conditioned \ff{}.\par\nobreak\smallskip

\begingroup
\setlength{\fboxsep}{4.5pt}
\noindent\fbox{\begin{minipage}{\dimexpr\linewidth-2\fboxsep-2\fboxrule\relax}
\scriptsize\ttfamily\raggedright\linespread{0.98}\selectfont
\setlength{\parskip}{1.2pt}
Output exactly one raw JSON object, starting with \{ and ending with \}. No Markdown or surrounding text. Fill this structure using unique double-quoted keys:\par
\{"bounds":\{\},\allowbreak"controls":\{\},\allowbreak"rationale":"..."\}

Determine what the material must do in the user's application. Preserve explicit requirements. Use materials knowledge to choose meaningful, feasible limits for qualitative goals. Consider their combined effect. Include only necessary constraints.

When the desired performance depends on multiple coupled properties, propose practical, mutually consistent numerical ranges for the supported properties. It is acceptable to cover a physically justified subset of the feasible design space. Do not leave actionable constraints solely in the rationale.

Start bounds and controls as empty objects. Add a key only when assigning a real constraint.

bounds: map each selected key to [lower,upper] using finite numbers in the indicated units. One end may be null. Keep lower <= upper. Use only these keys without units:\par
density (g/cm$^3$), bulk\_modulus\_vrh, shear\_modulus\_vrh, youngs\_modulus\_iso (GPa), formation\_energy\_per\_atom (eV/atom), magnetization\_vol (kA/m), band\_gap (eV).

controls: add only justified entries.\par
- electronic: "metal" or "nonmetal" ONLY if band\_gap is absent.\par
- crystal\_system: one string from triclinic, monoclinic, orthorhombic, tetragonal, trigonal, hexagonal, cubic.\par
- Use element lists only for explicit composition requirements. required means all must occur. excluded means none may occur. allowed is the complete set of permitted elements including every required element. Use nonempty arrays of distinct element symbols. Use at most 8 required elements. The lengths of required and allowed together must be at most 32. List at most 32 excluded elements separately. Omit allowed when only exclusions or required elements are specified. Never arbitrarily shorten a list. State unrepresentable requirements in rationale.

rationale: replace the placeholder with one short string explaining the limits, assumptions and unmet needs.

Before emitting JSON, delete all empty lists and unused keys inside both objects. If band\_gap is present, delete electronic. Keep excluded disjoint from both required and allowed. Keep all three top-level keys.

Format examples only. The numbers and selections are arbitrary. Choose fields and values independently for the actual request. Return just one object.\par
\{"bounds":\{"magnetization\_vol":[12,34]\},\allowbreak"controls":\{"crystal\_system":"trigonal",\allowbreak"electronic":"nonmetal"\},\allowbreak"rationale":"The interval and both categories are explicitly requested."\}\par
\{"bounds":\{"magnetization\_vol":[null,12]\},\allowbreak"controls":\{\},\allowbreak"rationale":"Only an upper limit is specified."\}
\end{minipage}}\par
\endgroup
\end{samepage}

\textbf{Decoding and validation.}
We set reasoning effort to high for GPT-6.3 and DeepSeek V4.1 Flash
and enabled JSON object mode for GPT-6.3. DeepSeek and Qwen4-35B-A3B-FP8
ran with thinking enabled at temperature 0.7, with output limits of
16,384 and 8,192 tokens, respectively.

We collected ten valid constraint sets per model and task. We checked
the JSON format, property names, numerical bounds and element lists,
retrying calls that failed validation. For eight Qwen4 requests, none
of the first six attempts yielded a valid response. We appended the
following instruction to the system prompt for subsequent attempts on
these requests alone.\par\nobreak
\begin{quote}\small\ttfamily\raggedright
Keep your analysis concise (under 1,000 tokens), choose one defensible set of limits promptly, and finish with the requested JSON.
\end{quote}
The 258 recorded calls yielded 150 valid constraint sets. One Qwen4
response specified both a positive lower bound on the band gap and
nonmetallic character. We kept the bound and removed the redundant
category.

\textbf{Crystal generation.}
We allocated 1,000 attempts to each constraint set, including repeated
sets. All methods used \ff{} with 150 flow integration steps and zero
lattice anti-annealing. For conditional generation, we set the coordinate
anti-annealing coefficient, time-grid shift and guidance weight to
$(a,s,w)=(4,1,3)$. For unconditional generation, we used an empty request
and $(96,6,1)$. We used the same 10,000 random seeds for each method and
task and evaluated a single unconditional sample pool on all five tasks.
Because the sampling parameters differed, the ratios in
Table~\ref{tab:application-main} compare the two protocols in full.

\textbf{Hand-specified constraints.}
We designed the manual inputs from the screening criteria
(Table~\ref{tab:app-examples}). The LLMs saw only the requests and prompts
above. All conditional methods used the same sampler and 10,000 attempts per task.

For mirror substrates, we swept ten density limits $d=2.2,2.4,\ldots,4.0$.
Pairing $\rho\le d$ with $E\ge75d$ ensures that every point in the
specified range satisfies $E/\rho\ge75$. For acoustic matching, we
targeted the midpoint $Z=19$~MRayl at ten densities $d=3,3.5,\ldots,7.5$.
At each centre, we chose $K=2G$ and solved $d(K+4G/3)=19^2$ for the
two moduli. Allowing $\rho$, $K$ and $G$ to vary independently by
$\pm4\%$ gives $18.24\le Z\le19.76$~MRayl under the isotropic
approximation. Each setting in these two tasks received 1,000 attempts.

We used one constraint set for each remaining task. We imposed the bulk
modulus threshold directly. For epitaxy, we required oxygen and used cubic
symmetry as a proxy for a square surface net. For auxeticity, we required
only cubic symmetry. We screened for lattice mismatch and directional
Poisson ratio after relaxation because neither is a direct input to \ff{}.

\textbf{Computational screening.}
We applied the same five steps to all methods. The unconditional pool
underwent Steps 1--3 once before screening for each task separately.
The denominators in Table~\ref{tab:design-needs} include failed attempts,
unconverged structures and duplicates.

\textbf{Step 1. Initial relaxation.}
We used FieldSense and ASE's \texttt{FrechetCellFilter}~\citep{larsen2017ase} to relax atomic
positions and cell vectors jointly. We ran BFGS for up to 130 steps and
then switched to FIRE. We retained structures that reached a maximum
atomic force norm of at most 0.02~eV/\AA{} and a maximum absolute stress
component of at most 0.10~GPa within 500 steps.

\textbf{Step 2. Thermodynamic screening and deduplication.}
For ORB, MACE and UMA, we computed signed energy differences relative to
each model's LeMat reference hull at the candidate composition. We required
their mean to be at most 0.10~eV/atom. Within each task and method, we clustered
structures of the same reduced formula using \texttt{pymatgen}
\texttt{StructureMatcher} (lattice, site and angle tolerances 0.2, 0.3
and $5^\circ$, primitive cells and volume scaling enabled). In each
cluster we kept the passing structure with the lowest mean hull
distance.

\textbf{Step 3. Refined relaxation.}
We repeated the FieldSense optimisation with tolerances of 0.003~eV/\AA{} and
0.08~GPa. Structures unconverged after 500 steps received up to 500 more.
We retained only converged structures.

\textbf{Step 4. Application screening.}
We recomputed properties on the refined structures and applied the same
criteria to all methods (Table~\ref{tab:app-examples}). For the four
elastic tasks, we applied $\pm0.75\%$ strain along each of six independent
components. At each fixed strain we relaxed the ions to 0.003~eV/\AA{}
within 380 steps. We obtained the stiffness matrix by central differences
of the stresses, symmetrised it and required all eigenvalues to be positive.
Voigt--Reuss--Hill moduli gave $E=9KG/(3K+G)$ and the longitudinal
impedance in the table. For auxetic crystals, we required space group
195--230 (\texttt{spglib} tolerance 0.05~\AA) and minimised the directional
Poisson ratio over orthogonal loading and transverse directions using the
full compliance tensor.

For epitaxy, we matched low-index planes ($|h|,|k|,|l|\leq2$) to square
surface cells of FieldSense-relaxed $\mathrm{SrTiO_3}$ ($a_0=3.9441$~\AA)
with area up to $16a_0^2$. For a film cell of area $n a_0^2$, we divided both substrate edge
lengths by $\sqrt{n}$ to obtain $a_1,a_2$. We used
mismatches $a_i/a_0-1$ and relative edge difference $2|a_1-a_2|/(a_1+a_2)$.
We required oxygen and at least one other element, with all other elements
restricted to metals, Ge or Sb.

\begin{table}[!htb]
\centering
\caption{\textbf{Generation constraints and screening criteria.}
We compare GPT-6.3's first valid proposal for each task with the hand-specified
inputs. Densities $\rho,d$ are in g/cm$^3$ and Young's, bulk and shear
moduli ($E,K,G$) in GPa. The acoustic row gives the centres of the
hand-specified intervals. All methods use the same screening criteria.}
\label{tab:app-examples}
\small
\setlength{\tabcolsep}{4pt}
\renewcommand{\arraystretch}{1.12}
\begin{tabular}{@{}p{.16\linewidth}p{.21\linewidth}p{.22\linewidth}p{.35\linewidth}@{}}
\toprule
Task & GPT-6.3 example & Hand-specified input & Acceptance criteria\\
\midrule
Mirror substrate &
$\rho\le3.5$, $E\ge350$, nonmetal &
$\rho\le d$, $E\ge75d$ &
$\rho\le4$, $E\ge150$, $E/\rho\ge75$. Exclude elemental Be.\\
Low compressibility &
$K\ge350$, metallic &
$K\ge300$ &
$K\ge300$.\\
Acoustic matching &
$\rho\in[2.6,2.7]$, $K\in[66,74]$, $G\in[45,55]$ &
$\rho=d$, $K=0.6(361/d)$, $G=0.3(361/d)$ &
Longitudinal impedance $Z=\sqrt{\rho(K+4G/3)}$ between 18 and 20~MRayl.\\
Epitaxial substrate &
Oxygen required &
Oxygen required, cubic symmetry &
Oxide with in-plane mismatch $+0.7\%$ to $+1.3\%$ on both axes, angle $90^\circ\pm1^\circ$ and relative edge difference $\le0.5\%$.\\
Auxetic crystal &
Cubic crystal system &
Cubic crystal system &
Cubic after relaxation with minimum directional Poisson ratio $\nu_{\min}\le-0.10$.\\
\bottomrule
\end{tabular}
\end{table}

\begin{samepage}
\textbf{Step 5. Phonon stability.}
We used FieldSense forces and Phonopy~\citep{togo2023phonopy} with two finite-displacement settings.
We required periodic image separations of at least 12 and 16~\AA{}, with
paired displacements of $\pm0.010$ and $\pm0.015$~\AA{}, respectively.
We searched a $12^3$ reciprocal grid, supercell-commensurate wave vectors
and high-symmetry paths (41 points per segment). In both calculations
the minimum frequency had to be at least $-0.1$~THz.
\end{samepage}

\begin{table}[!htb]
\centering
\caption{\textbf{Candidate counts after application and phonon screening.}
Each pair gives the counts after Steps 4 and 5, respectively. Final yields use
50,000 attempts per conditional method and 50,000 sample--task pairs
for the 10,000 unconditional samples evaluated on five tasks.}
\label{tab:design-needs}
\small
\setlength{\tabcolsep}{3pt}
\begin{tabular*}{\linewidth}{@{\extracolsep{\fill}}lrrrrr@{}}
\toprule
Task & Unconditional & Hand-specified & GPT-6.3 & DeepSeek & Qwen4\\
\midrule
Specific stiffness & 3 / 3 & 76 / 63 & 47 / 39 & 110 / 22 & 48 / 14\\
Bulk modulus & 2 / 2 & 1,385 / 1,320 & 323 / 317 & 691 / 678 & 343 / 325\\
Acoustic impedance & 218 / 138 & 488 / 313 & 137 / 81 & 492 / 298 & 197 / 147\\
Epitaxial substrate & 97 / 39 & 19 / 2 & 171 / 44 & 66 / 16 & 54 / 12\\
Auxeticity & 123 / 89 & 990 / 761 & 859 / 645 & 961 / 723 & 142 / 96\\
\midrule
Total & 443 / 271 & 2,958 / 2,459 & 1,537 / 1,126 & 2,320 / 1,737 & 784 / 594\\
Final yield & 0.542\% & 4.918\% & 2.252\% & 3.474\% & 1.188\%\\
\bottomrule
\end{tabular*}
\end{table}

\clearpage
\textbf{Examples of generated crystals.}
Figure~\ref{fig:application-crystals} shows a selection of crystals generated
by \ff{} for the five applications and their predicted properties.

\begin{figure}[!htbp]
\centering
\includegraphics[width=\textwidth]{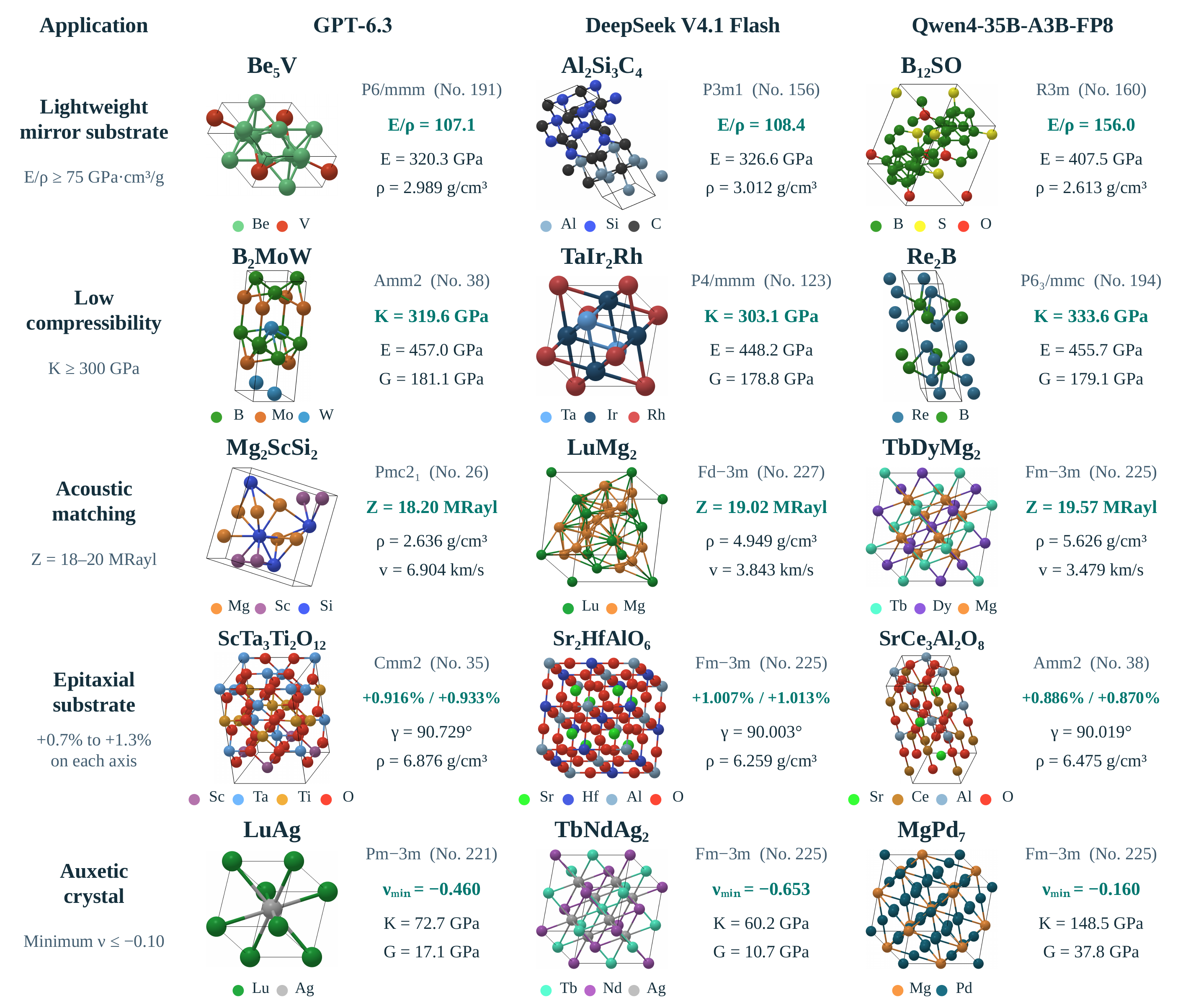}
\caption{\textbf{Crystals generated by \ff{} for five applications.}
Each row corresponds to an application and each column to the LLM that
proposed the generation constraints. Each panel shows the relaxed crystal
structure, chemical formula, space group and predicted properties.
For epitaxial substrates, the two percentages give the in-plane lattice
mismatches relative to $\mathrm{SrTiO_3}$. For auxetic crystals,
$\nu_{\min}$ is the minimum directional Poisson ratio.}
\label{fig:application-crystals}
\end{figure}

\endgroup

\end{document}